\documentclass[conference]{IEEEtran}
\IEEEoverridecommandlockouts
\usepackage{times}
\usepackage{amsmath,amssymb,amsthm,bm,graphicx,booktabs,array,url}
\usepackage{color}
\usepackage[hidelinks]{hyperref}
\newtheorem{theorem}{Theorem}
\newtheorem{lemma}[theorem]{Lemma}
\newtheorem{proposition}[theorem]{Proposition}
\newtheorem{definition}[theorem]{Definition}
\newtheorem{remark}[theorem]{Remark}
\newtheorem{corollary}[theorem]{Corollary}
\newcommand{\bPsi}{\boldsymbol{\Psi}}
\newcommand{\bR}{\boldsymbol{R}}
\newcommand{\bw}{\boldsymbol{\omega}}
\newcommand{\bv}{\boldsymbol{v}}
\newcommand{\bp}{\boldsymbol{p}}
\newcommand{\bx}{\boldsymbol{x}}
\newcommand{\bu}{\boldsymbol{u}}
\newcommand{\bJ}{\boldsymbol{J}}
\newcommand{\be}{\boldsymbol{e}}
\newcommand{\Lf}{\boldsymbol{L}_f}
\newcommand{\MT}{\boldsymbol{M}_T}
\newcommand{\Mt}[1]{\boldsymbol{M}_{\tau_{#1}}}
\newcommand{\ef}{\boldsymbol{e}_f}
\newcommand{\hatw}{[\bw]_\times}
\newcommand{\SO}{\mathrm{SO(3)}}
\newcommand{\yc}{\ensuremath{\checkmark}}
\newcommand{\nc}{\ensuremath{\times}}
\newcommand{\pc}{\ensuremath{\sim}}
\newcommand{\figfile}[2]{\IfFileExists{#1}{\includegraphics[width=#2]{#1}}{\fbox{\parbox[c][4.2cm][c]{\dimexpr#2-2\fboxsep-2\fboxrule\relax}{\centering\small Figure \texttt{\detokenize{#1}} (from the Kakute experiments) goes here.}}}}

\begin{document}
\title{Exact Input Coupling with Bounded Drift Residuals: Koopman Modeling and Control of Quadrotors}

\author{Chandan Kumar Sah and Jishnu Keshavan%
\thanks{The authors are with the Department of Mechanical Engineering, Indian Institute of Science, Bangalore, Karnataka 560012, India (email: chandanks@iisc.ac.in, kjishnu@iisc.ac.in).}}
\maketitle

\begin{abstract}
Koopman methods enable linear control of nonlinear robotic systems. However, exact finite-dimensional models remain rare, and the existing analytical quadrotor lift (KQ-LMPC~\cite{rajkumar2025real}) relies on a truncated expansion valid only at small body rates. We prove that no finite-dimensional observable space containing an attitude entry is invariant under the rigid-body drift. In contrast, the thrust and torque input generators admit exact finite-dimensional bilinear representations with constant input matrices, valid at arbitrary attitudes. This distinction motivates a construction that captures the input coupling exactly while confining approximation to the drift. We construct a $109$-dimensional bilinear Koopman model that closes the complete quadratic dictionary on SE(3), and prove that exactly $15$ additional spin-two observables are necessary and sufficient for thrust closure. The resulting drift residual is input-independent, vanishes on the physical coordinates, and admits an explicit bound in terms of body rate and translational speed. This bound yields a tracking guarantee for any controller that is
input-to-state stable with respect to the lifted model. When expressed relative to a planned maneuver, the same model has a residual that depends only on deviations from the plan. In simulation, bilinear MPC tracks six aggressive trajectories (up to $4.5\,\mathrm{m/s}$, $59^\circ$ tilt,
and $5\,\mathrm{rad/s}$) with errors within $0.61\,\mathrm{cm}$ of those obtained using nonlinear MPC with the exact plant, whereas an existing analytical Koopman MPC degrades or diverges. Hardware experiments demonstrate onboard operation at $100\,\mathrm{Hz}$ with tracking performance
comparable to nonlinear MPC, while the maneuver-relative model enables a $360^\circ$ flip at $18\,\mathrm{rad/s}$.
\noindent
\href{https://cks0314.github.io/GEBKD_project_page/}{\color{red}[Project page]}
\href{https://github.com/cks0314/GEBKD_project_page.git}{\color{red}[Code]\color{black}}
\end{abstract}

\IEEEpeerreviewmaketitle

Koopman operator theory provides a framework for representing nonlinear dynamical systems through the linear evolution of state observables~\cite{koopman1931hamiltonian,mezic2005spectral}. Finite-dimensional approximations of the Koopman operator have enabled practical model predictive control (MPC) of nonlinear systems. Extended dynamic mode decomposition (EDMD) constructs linear predictors over prescribed observable dictionaries~\cite{williams2015data,lusch2018deep}, which can be incorporated into convex MPC formulations~\cite{korda2018linear}. Subsequent developments have extended this framework to bilinear control models~\cite{sah2024real}, learned observables through deep autoencoders~\cite{lusch2018deep}, and physics-informed constructions that retain known system dynamics while learning unknown components~\cite{ristich2025physics,valva2024physics,bruder2025koopman}. Despite these advances, finite-dimensional Koopman models generally constitute approximations of the underlying dynamics, with their accuracy dependent on the operating regimes represented in the data~\cite{singh2025adaptive}. In particular, the existence of finite-dimensional invariant subspaces is uncommon, limiting their applicability and the guarantees that can be established beyond the sampled regimes~\cite{brunton2016koopman}.

\begin{figure}[!t]\centering
\includegraphics[width=\columnwidth]{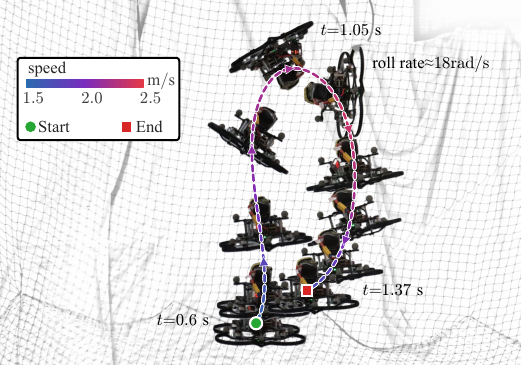}
\caption{Hardware demonstration of a $360^\circ$ quadrotor flip at $18$\,rad/s using onboard bilinear MPC with the proposed Koopman model, commanding collective thrust and body torques at $100$\,Hz.}
\label{fig:hero}
\end{figure}

These challenges are particularly relevant to quadrotor dynamics, where rotational and translational motions are coupled through the attitude-dependent thrust direction. Existing Koopman-based approaches to quadrotor modeling have predominantly relied on data-driven approximations. EDMD on $\mathrm{SE(3)}$ has been employed for quadrotor MPC~\cite{narayanan2023se}, learned eigenfunctions have been used to improve landing in ground effect~\cite{folkestad2020episodic}, and learned bilinear models with learned observable dictionaries have been demonstrated in flight~\cite{folkestad2021quadrotor}. Although these approaches demonstrate the potential of Koopman-based flight control, the learned models do not necessarily capture the underlying dynamics accurately, as their predictive fidelity depends on the observable dictionary and the representativeness of the training data. This limits their ability to generalize to aggressive maneuvers and operating conditions beyond the training regime, particularly in experimental implementations.

Closest to our work are analytical Koopman constructions derived directly from rigid-body dynamics. Zinage and Bakolas~\cite{zinage2021koopman}
developed such a construction using body rates, the pose matrix, and recursive powers of pose and body-rate terms. Their approach was validated in simulation, but did not include a corresponding controller design. Building on this construction, KQ-LMPC~\cite{rajkumar2025real} introduced a linear MPC formulation with a closed-loop stability
guarantee and demonstrated it on hardware. Both approaches rely on truncating an infinite observable family, with the truncation justified
only for body rates below $1/\sqrt{2}\,\mathrm{rad/s}$. By comparison, an $18\,\mathrm{rad/s}$ flip exceeds this bound by a factor of approximately $25$. Moreover, both approximate the input coupling through a state-dependent input matrix. In KQ-LMPC, this matrix is
evaluated along a previously predicted trajectory, making the input representation exact only along that trajectory. Table~\ref{tab:related} summarizes these approaches.

The preceding limitations reveal two distinct challenges in constructing finite-dimensional Koopman models for rigid-body systems: drift closure and input closure. Drift closure requires invariance of the observable space under the autonomous dynamics. We establish that no finite-dimensional space containing an attitude entry is invariant under rigid-body drift, implying an unavoidable truncation residual in any finite-dimensional attitude lift. Input closure, on the other hand, is complicated by the attitude-dependent thrust direction. Approximating this direction using a constant input matrix introduces an error of $2\sin(\theta/2)$ relative to hover. These distinct properties motivate treating the drift and input dynamics separately.

Accordingly, we retain the drift truncation residual explicitly, characterize its structure, establish that it vanishes on the physical observables, and derive a bound independent of body-rate magnitude. In contrast, we show that the thrust and torque generators admit exact finite-dimensional bilinear representations, closing on the state observables and their products with body rates. This yields exact input coupling without guide-trajectory approximations or restrictive body-rate bounds.
We further extend the construction to the complete quadratic dictionary of the physical state, making body-frame velocity and kinetic energy linear in the lifted coordinates. While torque closure is preserved, thrust closure requires additional observables. We establish that exactly $15$ spin-two observables are necessary and sufficient for this closure.

Finally, we evaluate the proposed construction in simulation and on hardware. In simulation, a bilinear MPC based on the proposed model tracks six 3D reference trajectories, with speeds up to $4.5$\,m/s, tilt angles up to $59^\circ$, and body rates up to $5$\,rad/s. Its RMS position error remains within $0.61$\,cm of that achieved by nonlinear MPC using the exact plant model, whereas KQ-LMPC exhibits degraded performance or divergence. Hardware experiments demonstrate onboard execution of the proposed bilinear MPC with collective thrust and body torques as control inputs. The controller tracks five three-dimensional trajectories at speeds up to $2$\,m/s with accuracy comparable to nonlinear MPC and successfully executes a $360^\circ$ flip at $18$\,rad/s (Fig.~\ref{fig:hero}), demonstrating the applicability of the proposed model to aggressive maneuvers.

The main contributions are:
\begin{enumerate}
    \item We prove that no finite-dimensional drift-invariant observable space containing an attitude entry exists, establishing the necessity of an approximate drift representation.

    \item We derive exact bilinear generators for both thrust and torque channels, and show that closing the quadratic dictionary under thrust requires $15$ additional observables.

    \item We derive an explicit drift-remainder bound that vanishes on physical observables and holds without restricting the body rate. We further establish a tracking-error bound for any controller that renders the lifted dynamics input-to-state stable.

    \item We develop a trajectory-relative bilinear model with reference-dependent coefficients and a remainder that depends only on deviations from the planned trajectory.

    \item We validate the framework in simulation and hardware, demonstrating near-NMPC tracking up to $5$\,rad/s while outperforming KQ-LMPC~\cite{rajkumar2025real}, statistically equivalent tracking to NMPC in hardware across five 3D paths, and a planned flip (Fig.~\ref{fig:hero}).
\end{enumerate}

The rest of the paper is structured as follows: Section~\ref{sec:bg} introduces the dynamics, the Koopman generator, and the observable dictionary.
Sections~\ref{sec:closure}--\ref{sec:refplan} develop the theory: exact input closure, the drift obstruction and its residual bound, and the
maneuver-relative model. Section~\ref{sec:control} presents the bilinear MPC, and Sections~\ref{sec:numval}--\ref{sec:hw} report the simulations and hardware experiments.

\begin{table*}[!t]
\centering
\caption{Koopman literature relevant to quadrotor control. \yc~present, \nc~absent, \pc~partial or restricted.}
\label{tab:related}
\setlength{\tabcolsep}{5pt}
\footnotesize
\begin{tabular}{@{}lcclcccc@{}}
\toprule
Method
& \shortstack{Quadrotor}
& \shortstack{Physics-informed}
& \shortstack{Model type}
& Lift
& \shortstack{Exact coupling}
& \shortstack{Formal certificate}
& Hardware\\
\midrule
SE(3) Koopman-MPC \cite{narayanan2023se}          & \yc & \pc & Linear     & EDMD          & \nc & \nc & \nc\\
Koopman NMPC \cite{folkestad2021quadrotor} & \yc & \nc & Bilinear   & Learned       & \nc & \nc & \yc\\
Deep Koopman MPC \cite{el2026real}          & \yc & \nc & Linear     & Deep          & \nc & \nc & \nc\\
Adaptive residual Koopman \cite{jin2025differentiable}        & \yc & \yc & Residual   & Learned       & \nc & \pc & \yc\\
Analytical SE(3) lift \cite{zinage2021koopman}         & \yc & \yc & Linear     & Analytic      & \pc & \nc & \nc\\
Eigenfunction Koopman-MPC \cite{martini2025koopman}    & \yc & \yc & Quasi-lin. & Analytic      & \pc & \nc & \nc\\
KQ-LMPC \cite{rajkumar2025real}                     & \yc & \yc & Quasi-lin. & Analytic      & \pc & \yc & \yc\\
\textbf{This work}                              & \yc & \yc & Bilinear   & Analytic      & \yc & \pc$^{c}$ & \yc\\
\bottomrule
\end{tabular}\\[2pt]
{\footnotesize
 $^{c}$A proved remainder bound, and a tracking bound conditional on an input-to-state-stable (ISS) controller.
}
\end{table*}

\section{Preliminaries}\label{sec:bg}
\subsection{Quadrotor dynamics}\label{sec:dyn}
We consider a quadrotor with state $\bx=(\bR,\bp,\bw,\bv)$, where
$\bR\in\SO$ denotes the body-to-world rotation, $\bp$ the position, $\bw$ the body-frame angular velocity, and $\bv$ the world-frame velocity. Let $m$ denote the mass, $\bJ=\bJ^\top\succ0$ the inertia matrix, $g$ the gravitational acceleration, $T$ the collective
thrust, and $\boldsymbol{\tau}$ the body torque. We also define $\be_3=(0,0,1)^\top$ and let $\hatw$ denote the skew-symmetric matrix satisfying $\hatw\boldsymbol{a}=\bw\times\boldsymbol{a}$.
The rigid-body dynamics are then given by
\begin{align}
\dot{\bR}&=\bR\hatw, & \dot{\bp}&=\bv,\label{eq:kin}\\
\bJ\dot{\bw}&=\boldsymbol{\tau}-\bw\times \bJ\bw, &
m\dot{\bv}&=T\bR\be_3-mg\be_3.\label{eq:dyn}
\end{align}

These dynamics are control-affine and can be expressed as $\dot{\bx} = \boldsymbol{f}(\bx) + T\boldsymbol{b}_T(\bx)
+\sum_i\tau_i\boldsymbol{b}_{\tau_i}$, where the drift
$\boldsymbol{f}$ comprises the kinematics, gyroscopic term, and gravity, while the input vector fields are
\begin{equation}\label{eq:inputfields}
\boldsymbol{b}_T(\bx)=\tfrac1m \bR\be_3\ \text{(on $\bv$)},\qquad
\boldsymbol{b}_{\tau_i}=\bJ^{-1}\be_i\ \text{(on $\bw$)}.
\end{equation}

Thus, the torque vector fields are constant, whereas the thrust vector field depends on the attitude. Finally, we define the torque-free angular acceleration as
$\dot{\bw}_{\!f}(\bw):=-\bJ^{-1}(\bw\times\bJ\bw)$. Aerodynamic forces and actuator dynamics are not considered.

\subsection{Koopman Generator and Bilinear Lifting}\label{sec:koop}
The Koopman framework represents nonlinear dynamics through the evolution of functions of the system state, referred to as \emph{observables}. For a system governed by $\dot{\bx} = \boldsymbol{F}(\bx)$, the \emph{Koopman generator}
$L_{\boldsymbol{F}}$ characterizes the rate of change of an observable $h(\bx)$ along system trajectories as
\begin{equation}
L_{\boldsymbol{F}}h:=\nabla h\cdot\boldsymbol{F},
\qquad
\tfrac{d}{dt}h(\bx(t))
=(L_{\boldsymbol{F}}h)(\bx(t)).
\end{equation}

The generator is linear in the observable, irrespective of the nonlinearity of $\boldsymbol{F}$. This property motivates the use of finite-dimensional observable dictionaries: if the generator maps each observable to a constant linear combination of
observables within the same dictionary, the resulting dynamics admit a linear representation in the lifted coordinates.

In addition, the generator is linear in the vector field. Since the quadrotor dynamics are affine in the control inputs, the evolution of any observable can be expressed exactly as
\begin{equation}\label{eq:controlled-gen}
\tfrac{d}{dt}h
=L_{\boldsymbol{f}}h
+T\,L_{\boldsymbol{b}_T}h
+\textstyle\sum_i\tau_i\,L_{\boldsymbol{b}_{\tau_i}}h.
\end{equation}

Thus, the drift and individual input channels contribute through separate generators, allowing their closure properties to be analyzed independently. This structure naturally leads to a bilinear lifted representation. In particular, let $\bPsi(\bx)$ denote a vector of observables. If the drift and each input generator map $\bPsi$ to a constant matrix
multiplying $\bPsi$, then \eqref{eq:controlled-gen} yields

\begin{equation*}
\dot{\bPsi}
=\Big(\boldsymbol{A}+T\MT
+\textstyle\sum_i\tau_i\Mt{i}\Big)\bPsi,
\end{equation*}

which is linear in the lifted state for fixed inputs and bilinear in the lifted state and control inputs.

\begin{definition}\label{def:bilin}
Input channel $k$ is \emph{exactly bilinear} in $\bPsi$ if there is a constant matrix $\boldsymbol{M}_k$ with $L_{\boldsymbol{b}_k}\bPsi(\bx)=\boldsymbol{M}_k\bPsi(\bx)$ for every state $\bx$.
\end{definition}

The central question is whether the drift and input generators in \eqref{eq:controlled-gen} admit finite-dimensional closure over a common observable dictionary. We work in continuous time, where exact bilinearity is expressed directly through the Koopman generator. By \eqref{eq:controlled-gen}, the input enters additively, allowing an exact lifted model of the form $\dot{\bPsi} = (\boldsymbol{A} + u\boldsymbol{M})\bPsi$. However, this structure is not generally preserved under time discretization. For a zero-order-hold input $u_k$ over an interval $\Delta t$, the exact flow is
$\bPsi_{k+1} =e^{\Delta t(\boldsymbol{A}+u_k\boldsymbol{M})}\bPsi_k =(\boldsymbol{I}
+\Delta t(\boldsymbol{A}+u_k\boldsymbol{M})
+\tfrac{\Delta t^2}{2}(\boldsymbol{A}+u_k\boldsymbol{M})^2
+\cdots )\bPsi_k,$
which contains higher-order powers of $u_k$. Moreover, this flow generally differs from the sequential application of the drift and input flows,
$e^{\Delta t\boldsymbol{A}}e^{\Delta t u_k\boldsymbol{M}}$,
unless $\boldsymbol{A}$ and $\boldsymbol{M}$ commute.
Consequently, an exact continuous-time bilinear lift does not generally yield an exact discrete-time bilinear model. We therefore retain the continuous-time formulation and discretize the lifted dynamics only within the controller using a standard
numerical integrator. The resulting discretization error is that of the integrator and vanishes as $\Delta t\to0$.

\subsection{Observable Dictionary}\label{sec:basisdef}
The \emph{base dictionary} comprises the constant observable $1$,
the position, and all monomials of degree at most two in the
dynamic coordinates $(\bR,\bw,\bv)$ that are at most linear in
$\bR$. It is organized into ten classes:
\begin{center}
\setlength{\tabcolsep}{3pt}
\begin{tabular}{@{}llr@{\qquad}llr@{}}
$C_1$ & $1$ & $1$ & $C_6$ & $R_{ij}\omega_k$ & $27$\\
$C_2$ & $R_{ij}$ & $9$ & $C_7$ & $R_{ij}v_k$ & $27$\\
$C_3$ & $p_k$ & $3$ & $C_8$ & $\omega_a\omega_b$, $a\le b$ & $6$\\
$C_4$ & $\omega_l$ & $3$ & $C_9$ & $\omega_av_b$ & $9$\\
$C_5$ & $v_l$ & $3$ & $C_{10}$ & $v_av_b$, $a\le b$ & $6$
\end{tabular}
\end{center}
The resulting dictionary contains $94$ observables. The first five classes, $C_1$-$C_5$, comprise the constant and physical state coordinates $(\bR,\bp,\bw,\bv)$ and are referred to as
the \emph{physical rows}. The remaining classes consist of quadratic products of the state coordinates. Beyond representing the physical state, the additional observables serve two purposes. First, they make quantities relevant to control objectives and constraints linear in the lifted coordinates. For instance, the body-frame velocity $\bR^\top\bv$ is represented by $C_7$, while the translational
and rotational kinetic energies are represented by $C_{10}$ and $C_8$, respectively. Second, they provide the closure required by the input generators. Specifically, the physical rows together with $C_6$ and $C_8$ form a $52$-dimensional dictionary that is closed under both input generators and the
retained drift (Table~\ref{tab:generators}), while a
$40$-dimensional subset suffices for state prediction
(Section~\ref{sec:core}). The complete quadratic dictionary additionally requires $C_7$, $C_9$, and $C_{10}$. However, including these classes introduces an additional closure requirement: the thrust generator maps observables $R_{ij}v_k$ to products $R_{ij}R_{k3}$, which are not all
contained in the base dictionary. We show that exactly $15$ additional observables, collected in $C_q$, are necessary and sufficient to achieve closure under this channel (Section~\ref{sec:peterweyl}). The resulting full dictionary $\bPsi:\bx\mapsto\mathbb{R}^{109}$ is obtained by augmenting the 94-dimensional base dictionary with these 15 additional thrust observables.


\begin{table*}[!t]
\centering
\caption{The three generators applied to every class of observables. Here $\kappa_l=(\bJ^{-1})_{li}$ for torque channel $i$, and $\dot{\bw}_{\!f}=-\bJ^{-1}(\bw\times\bJ\bw)$. $\dagger$: outside the base dictionary.}
\label{tab:generators}
\footnotesize
\setlength{\tabcolsep}{4pt}
\renewcommand{\arraystretch}{0.95}
\setlength{\abovecaptionskip}{2pt}
\setlength{\belowcaptionskip}{2pt}
\begin{tabular}{@{}l c c c l l@{}}
\toprule
Class & $\#$ 
& Torque $L_{\boldsymbol b_{\tau_i}}$
& Thrust $L_{\boldsymbol b_T}$
& Kept $\Lf\bPsi$
& Remainder $\ef$ \\
\midrule
$C_1$: $1$ 
& 1 & $0$ & $0$ & $0$ & $0$ \\
$C_2$: $R_{ij}$ 
& 9 & $0$ & $0$ & $\sum_s R_{is}(\hatw)_{sj}$ $[C_6]$ & $0$ \\
$C_3$: $p_k$ 
& 3 & $0$ & $0$ & $v_k$ $[C_5]$ & $0$ \\
$C_4$: $\omega_l$ 
& 3 & $\kappa_l$ $[C_1]$ & $0$ & $(\dot{\bw}_{\!f})_l$ $[C_8]$ & $0$ \\
$C_5$: $v_l$ 
& 3 & $0$ & $\tfrac1m R_{l3}$ $[C_2]$ & $-g\delta_{l3}$ $[C_1]$ & $0$ \\
$C_6$: $R_{ij}\omega_k$ 
& 27 & $\kappa_kR_{ij}$ $[C_2]$ & $0$ & $0$ & $(\bR\hatw)_{ij}\omega_k+R_{ij}(\dot{\bw}_{\!f})_k$ \\
$C_7$: $R_{ij}v_k$ 
& 27 & $0$ & $\tfrac1mR_{ij}R_{k3}$ & $-g\delta_{k3}R_{ij}$ $[C_2]$ & $(\bR\hatw)_{ij}v_k$ \\
$C_8$: $\omega_a\omega_b$, $a\leq b$ 
& 6 & $\kappa_a\omega_b+\kappa_b\omega_a$ $[C_4]$ & $0$ & $0$ & $(\dot{\bw}_{\!f})_a\omega_b+\omega_a(\dot{\bw}_{\!f})_b$ \\
$C_9$: $\omega_av_b$ 
& 9 & $\kappa_av_b$ $[C_5]$ & $\tfrac1m\omega_aR_{b3}$ $[C_6]$ & $-g\delta_{b3}\omega_a$ $[C_4]$ & $(\dot{\bw}_{\!f})_av_b$ \\
$C_{10}$: $v_av_b$, $a\leq b$ 
& 6 & $0$ & $\tfrac1m(v_aR_{b3}+v_bR_{a3})$ $[C_7]$ & $-g(\delta_{a3}v_b+\delta_{b3}v_a)$ $[C_5]$ & $0$ \\
$C_q$: $R_{ab}R_{c3}$ 
& 15 & $0$ & $0$ & $0$ & $(\bR\hatw)_{ab}R_{c3}+R_{ab}(\bR\hatw)_{c3}$ \\
\bottomrule
\end{tabular}
\end{table*}

\begin{figure*}[!t]\centering
\includegraphics[width=0.9\textwidth]{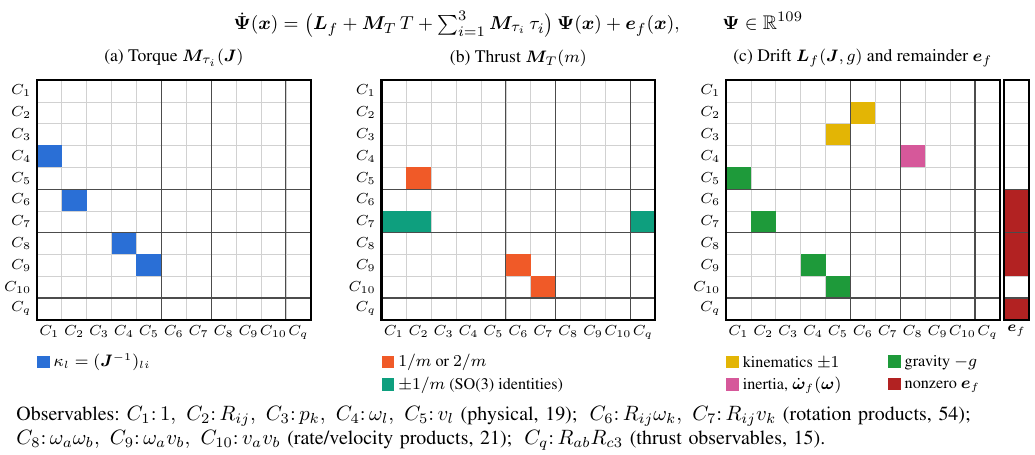}
\caption{Block structure of the exact bilinear Koopman model~\eqref{eq:bilmodel}. Rows and columns denote observable classes; coloured cells indicate nonzero generator mappings, with colour encoding the corresponding entry values. Red marks classes with nonzero drift remainder $\ef$. See Table~\ref{tab:generators} for the entries.}
\label{fig:model}\end{figure*}

\section{Drift Closure}\label{sec:closure}
A principal-axis spin keeps the angular velocity constant, causing the attitude to rotate at the spin rate $c$. Because $c$ can be chosen arbitrarily, the attitude can oscillate at any frequency.
However, a finite-dimensional drift-invariant dictionary containing an attitude entry would require that entry to satisfy a constant-coefficient linear ODE, whose solutions involve only finitely many frequencies. This is incompatible with the
arbitrary choice of $c$ and therefore precludes finite closure.

\begin{proposition}\label{prop:noclose}
Let $\mathcal{V}$ be a finite-dimensional space of smooth observables satisfying $L_{\boldsymbol{f}}\mathcal{V}\subseteq\mathcal{V}$. Then $\mathcal{V}$ cannot contain any attitude entry $R_{ij}$.
\end{proposition}

\begin{proof}
Suppose, for contradiction, that $R_{ij}\in\mathcal{V}$ and $\dim\mathcal{V}=d$. Since $L_{\boldsymbol{f}}\mathcal{V}\subseteq\mathcal{V}$, the $d+1$ observables $R_{ij},L_{\boldsymbol{f}}R_{ij},\ldots,L_{\boldsymbol{f}}^dR_{ij}$ belong to $\mathcal{V}$ and are therefore linearly dependent. Thus, for some constants $a_0,\ldots,a_d$, not all zero, $\sum_{k=0}^{d}a_kL_{\boldsymbol{f}}^kR_{ij}=0$. Let $K$ be the largest index for which $a_K\ne0$. Necessarily $K\ge1$, since $R_{ij}$ is not identically zero. Along any solution $\bx(t)$ of the drift dynamics, $y(t):=R_{ij}(\bx(t))$ consequently satisfies the fixed constant-coefficient ODE $\sum_{k=0}^{K}a_ky^{(k)}(t)=0$. Its characteristic polynomial $p(\lambda):=\sum_{k=0}^{K}a_k\lambda^k$ has a finite set of roots $\Lambda$, independent of the initial state. Hence every such $y(t)$ is a linear combination of the finitely many modes $t^re^{\lambda t}$, where $\lambda\in\Lambda$ and $r$ ranges below the corresponding root multiplicity.

Now choose a unit principal axis $\boldsymbol{n}$ of $\bJ$ such that $\boldsymbol{n}\times\be_j\ne0$; such an axis exists because the principal axes span $\mathbb{R}^3$. For any $c>0$, the initial angular velocity $\bw(0)=c\boldsymbol{n}$ yields a steady spin, since $\bw\times\bJ\bw=0$. The attitude therefore evolves according to Rodrigues' formula:
$\bR(t)\be_j=\bR(0)\big[\be_j+\sin(ct)(\boldsymbol{n}\times\be_j)
+(1-\cos(ct))\,\boldsymbol{n}\times(\boldsymbol{n}\times\be_j)\big].$
Choose $\bR(0)$ so that its $i$-th row $\boldsymbol{r}_i^\top$ satisfies $\beta:=\boldsymbol{r}_i^\top(\boldsymbol{n}\times\be_j)\ne0$. Then $y(t)=R_{ij}(t)=\alpha+\beta\sin(ct)+\gamma\cos(ct)$, where $\alpha,\beta,\gamma$ are constants and $\beta\ne0$.

The exponential-polynomial modes $t^re^{\lambda t}$ associated with distinct $(\lambda,r)$ are linearly independent. Since $y(t)$ must lie in the finite-dimensional span determined by $\Lambda$, its nonzero sinusoidal component requires both exponents $\lambda=\pm\mathrm{i}c$ to belong to $\Lambda$. But $c>0$ is arbitrary, so $\Lambda$ must contain infinitely many distinct roots, contradicting its finiteness. Thus no finite-dimensional drift-invariant space can contain $R_{ij}$.
\end{proof}

The argument relies only on steady rotation about a principal axis
and therefore holds for any inertia tensor, including the
isotropic case. It does not, however, preclude all
finite-dimensional invariant subspaces. For instance,
$\mathrm{span}\{1,p_k,v_k\}$ is invariant under the linear
translational drift, as are spaces spanned by conserved
quantities of the Euler equations. Rather, it rules out a
finite-dimensional Koopman model that contains the attitude and
can therefore represent the thrust direction. Any apparent
finite-dimensional drift closure must consequently be approximate. In~\cite{rajkumar2025real}, the neglected terms grow
with $\|\bw\|$, thereby imposing a restriction on the angular
rate. Later, we explicitly retain the drift remainder and derive a bound on its magnitude.

\section{Exact Bilinear Input Coupling}\label{sec:bilinear}
\subsection{Exact Torque-Channel Closure}\label{sec:torque}

\begin{theorem} \label{thm:torque}
For each $i\in\{1,2,3\}$, there exists a constant matrix $\Mt{i}$, depending only on $\bJ$, such that $L_{\boldsymbol{b}_{\tau_i}}\bPsi=\Mt{i}\bPsi$. The only nonzero rows of $\Mt{i}$ correspond to the observable classes $C_4$, $C_6$, $C_8$, and $C_9$. Its entries are given in Appendix~\ref{app:Mtau}.
\end{theorem}

\begin{proof}
Since $\boldsymbol{b}_{\tau_i}=\bJ^{-1}\be_i$ is constant and acts only on $\bw$, the torque generator is $L_{\boldsymbol{b}_{\tau_i}}=\sum_l\kappa_l\,\partial/\partial\omega_l$, where $\kappa_l:=(\bJ^{-1})_{li}$. Therefore every observable independent of $\bw$, namely those in $C_1$-$C_3$, $C_5$, $C_7$, $C_{10}$, and $C_q$ is reduced to $0$. On the remaining classes, its action is
\[
\begin{aligned}
\omega_l&\mapsto\kappa_l, & R_{ab}\omega_l&\mapsto\kappa_lR_{ab},\\
\omega_a\omega_b&\mapsto\kappa_a\omega_b+\kappa_b\omega_a, & \omega_av_b&\mapsto\kappa_av_b.
\end{aligned}
\]
Each image is a constant linear combination of observables in the dictionary. Collecting these coefficients yields the constant matrix $\Mt{i}$ and establishes $L_{\boldsymbol{b}_{\tau_i}}\bPsi=\Mt{i}\bPsi$ for all states.
\end{proof}


\subsection{The Thrust Channel and the Price of Completeness}
\label{sec:peterweyl}

By~\eqref{eq:inputfields}, the thrust generator is
$L_{\boldsymbol{b}_T}=\frac{1}{m}\sum_k R_{k3}\,\partial/\partial v_k$,
which replaces a velocity factor by a component of the thrust direction
$\bR\be_3$. On the $52$ observables comprising the physical rows and
$C_6$, $C_8$, its action is already contained in the dictionary; in
particular, $v_l\mapsto R_{l3}/m$. On the complete quadratic dictionary,
all images remain in the dictionary except those of $C_7$, for which
$R_{ij}v_k\mapsto R_{ij}R_{k3}/m$. Thus, closure under thrust requires
the products $S:=\{R_{ij}R_{k3}\}_{i,j,k=1}^3$ to lie in the observable
span.

The $27$ products in $S$ are not independent. Orthogonality and the
cofactor identities of $\SO$ express some of them in terms of
constants and rotation entries; for instance,
$R_{33}^2=1-R_{13}^2-R_{23}^2$ and
$R_{21}R_{13}-R_{11}R_{23}=R_{32}$. The remaining dimension is
determined by the decomposition of the tensor product of two
three-dimensional rotation representations into irreducible components of angular momentum $0$, $1$, and $2$. The first two components correspond to constants and rotation entries, already present in the dictionary; only the component of angular momentum $2$ contributes new observables.

\begin{theorem}\label{thm:pw}
As subspaces of $L^2(\SO)$, $\dim\mathrm{span}\,S=22$ and
$\dim\big(\mathrm{span}\,S+\mathrm{span}\{1,R_{mn}\}\big)=25$.
Consequently, $S$ contributes exactly $15$ dimensions beyond
$\mathrm{span}\{1,R_{mn}\}$, corresponding to its angular-momentum-$2$
component.
\end{theorem}

\begin{proof}
The products can be written as
$R_{ij}R_{k3}=(\be_i\otimes\be_k)^\top
(\bR\otimes\bR)(\be_j\otimes\be_3)$.
Identify $\mathbb{R}^3\otimes\mathbb{R}^3$ with the space of
$3\times3$ matrices, which decomposes as
$V_0\oplus V_1\oplus V_2$, where $V_0$, $V_1$, and $V_2$ are,
respectively, the trace, antisymmetric, and symmetric-traceless
subspaces, of dimensions $1$, $3$, and $5$. Each subspace is invariant
under $\bR\otimes\bR$, and the induced action is the irreducible
representation $\rho_\ell$ of $\SO$ of dimension $2\ell+1$.
In particular, $\rho_1(\bR)=\bR$, since
$\bR(\boldsymbol{a}\times\boldsymbol{b})
=(\bR\boldsymbol{a})\times(\bR\boldsymbol{b})$ for
$\det\bR=1$.

Let $P_\ell$ denote the projection onto $V_\ell$ and
$W:=\mathrm{span}\{\be_j\otimes\be_3:j=1,2,3\}$. Since the vectors
$\be_i\otimes\be_k$ span the full tensor space, the products in $S$
generate the matrix-coefficient spaces
$\mathcal{S}_\ell:=\mathrm{span}\{
\boldsymbol{u}^{\top}\rho_\ell(\bR)\boldsymbol{w}:
\boldsymbol{u}\in V_\ell,\,
\boldsymbol{w}\in P_\ell W\}$, and
$\mathrm{span}\,S=\mathcal{S}_0\oplus\mathcal{S}_1\oplus
\mathcal{S}_2$.

By the Peter--Weyl theorem~\cite{tom1985representations}, each
$\mathcal{S}_\ell$ lies in the matrix-coefficient space
$\mathcal{H}_\ell$ associated with $\rho_\ell$. These spaces are
mutually orthogonal, with $\mathcal{H}_0$ consisting of constants and
$\mathcal{H}_1=\mathrm{span}\{R_{mn}\}$. Schur orthogonality gives
$\dim\mathcal{S}_\ell=(2\ell+1)\dim P_\ell W$.

The projections of $\be_j\otimes\be_3$ have dimensions
$\dim P_0W=1$, $\dim P_1W=2$, and $\dim P_2W=3$: the trace
projection is nonzero only for $j=3$, the antisymmetric projection
only for $j=1,2$, and the three symmetric-traceless projections are
linearly independent. Hence
$\dim\mathrm{span}\,S=1(1)+3(2)+5(3)=22$.

Moreover, $\mathcal{S}_0\oplus\mathcal{S}_1\subseteq
\mathcal{H}_0\oplus\mathcal{H}_1=\mathrm{span}\{1,R_{mn}\}$,
whereas $\mathcal{S}_2\subseteq\mathcal{H}_2$ is orthogonal to this
space. Since $\dim\mathrm{span}\{1,R_{mn}\}=10$ and
$\dim\mathcal{S}_2=5(3)=15$, it follows that
$\dim\big(\mathrm{span}\,S+\mathrm{span}\{1,R_{mn}\}\big)=25$.
Thus, the additional component has exactly $15$ dimensions.
\end{proof}

The theorem establishes the required dimension, but not a particular
choice of observables. Any $15$ elements of $S$ that are linearly
independent modulo $\mathrm{span}\{1,R_{mn}\}$ provide a valid basis
for the additional thrust observables.

\begin{definition}\label{def:bilbasis}
Write $q_{abc}:=R_{ab}R_{c3}$ and let $C_q$ consist of the $15$ products with $(a,b,c)$ in
\begin{equation*}
\begin{aligned}
&(1,1,1),(1,1,2),(1,1,3),(1,2,1),(1,2,2),\\
&(1,2,3),(1,3,1),(1,3,2),(1,3,3),(2,1,2),\\
&(2,1,3),(2,2,2),(2,2,3),(2,3,2),(2,3,3).
\end{aligned}
\end{equation*}
The full dictionary is $\bPsi=(C_1,\dots,C_{10},C_q)\in\mathbb{R}^{109}$.
\end{definition}

\begin{lemma}\label{lem:valid}
The $12$ products in $S$ not included in $C_q$ can be expressed as linear combinations of elements of $C_q$, $C_2$, and the constant observable $1$ (Appendix~\ref{app:MT}). Hence, $\mathrm{span}\,S\subseteq\mathrm{span}\{1,R_{mn},q_{abc}\}$, and the $15$ products in $C_q$ are linearly independent modulo $\mathrm{span}\{1,R_{mn}\}$.
\end{lemma}

\begin{proof}
The $12$ identities, derived in Appendix~\ref{app:MT} using the orthogonality and cofactor identities of $\SO$ (Lemma~\ref{lem:so3}), establish the stated inclusion. By Theorem~\ref{thm:pw}, $\mathrm{span}\,S+\mathrm{span}\{1,R_{mn}\}$ has dimension $25$. The inclusion therefore gives
$\mathrm{span}\{1,R_{mn},q_{abc}\}=\mathrm{span}\,S+\mathrm{span}\{1,R_{mn}\}$.
Since $\mathrm{span}\{1,R_{mn}\}$ has dimension $10$, the $15$ products in $C_q$ must be linearly independent modulo this space.
\end{proof}

\begin{theorem}\label{thm:thrust}
There exists a constant matrix $\MT\in\mathbb{R}^{109\times109}$, depending only on $m$, such that $L_{\boldsymbol{b}_T}\bPsi=\MT\bPsi$. Its only nonzero rows correspond to the classes $C_5$, $C_7$, $C_9$, and $C_{10}$, while the rows associated with $C_q$ vanish. The entries of $\MT$ are given in Appendix~\ref{app:MT}.
\end{theorem}

\begin{proof}
The thrust generator $L_{\boldsymbol{b}_T}=\frac{1}{m}\sum_k R_{k3}\,\partial/\partial v_k$ differentiates only with respect to $\bv$. Hence, all observables independent of $\bv$, including those in $C_q$, are mapped to zero. The images of the classes $C_5$, $C_9$, and $C_{10}$ lie in $C_2$, $C_6$, and $C_7$, respectively, with constant coefficients determined by $1/m$ (or $2/m$ for quadratic velocity terms). For $C_7$, the generator maps $R_{ij}v_k$ to $R_{ij}R_{k3}/m$. By Lemma~\ref{lem:valid}, each such product is a fixed linear combination of observables in $\bPsi$. Thus, every generator image belongs to $\mathrm{span}\,\bPsi$ with constant coefficients. Collecting these coefficients yields $\MT$ and establishes the result.
\end{proof}

\begin{corollary}\label{prop:necessity}
Any augmentation $\mathcal{Q}$ of the base dictionary that yields exact bilinearity of the thrust channel must add at least $15$ dimensions to the base observable span.
\end{corollary}

\begin{proof}
Exact bilinearity requires the thrust-generated products $S=\{R_{ij}R_{k3}\}_{i,j,k=1}^3$, arising from the $C_7$ observables, to lie in the augmented dictionary span. Since these products depend only on $\bR$, any such function representable by the base dictionary must belong to $\mathrm{span}\{1,R_{mn}\}$: evaluating a base-dictionary expansion at $\bp=\bw=\bv=0$ eliminates all terms except those in $C_1$ and $C_2$. By Theorem~\ref{thm:pw}, $\mathrm{span}\,S$ contains $15$ dimensions outside $\mathrm{span}\{1,R_{mn}\}$. The augmentation $\mathcal{Q}$ must therefore provide at least these $15$ additional dimensions.
\end{proof}

\subsection{The Bilinear Model}\label{sec:bilmodel}

The drift is the only generator that does not close exactly in the
dictionary. Applying the product rule $L_{\boldsymbol{f}}(gh)=(L_{\boldsymbol{f}}g)h+g\,L_{\boldsymbol{f}}h$ to the observables, using
$L_{\boldsymbol{f}}R_{ij}=(\bR\hatw)_{ij}$,
$L_{\boldsymbol{f}}p_k=v_k$,
$L_{\boldsymbol{f}}\omega_l=(\dot{\bw}_{\!f})_l$, and
$L_{\boldsymbol{f}}v_k=-g\delta_{k3}$, yields
$L_{\boldsymbol{f}}\psi$ for every $\psi\in\bPsi$.
The last two columns of Table~\ref{tab:generators} decompose each
derivative into a dictionary component and a remainder. The dictionary components define the
constant matrix $\Lf$, while the remaining terms define $\ef$.
Combining these with the input generators gives the lifted model
\begin{equation}\label{eq:bilmodel}
\dot{\bPsi}(\bx){=}\Big(\Lf+T\MT+\textstyle\sum_{i=1}^{3}\tau_i\Mt{i}\Big)\bPsi(\bx)+\ef(\bx),
\; \bPsi\in\mathbb{R}^{109}.
\end{equation}

\begin{theorem}
\label{thm:bilmodel}
Let $\Lf$ and $\ef$ be defined by Table~\ref{tab:generators}, and let
$\MT$ and $\Mt{i}$ be the constant input matrices from
Theorems~\ref{thm:thrust} and~\ref{thm:torque}. Along every solution
of~\eqref{eq:kin}-\eqref{eq:dyn}, and for every input signal, the
lifted dynamics satisfy the identity~\eqref{eq:bilmodel}.
Moreover, $\ef$ vanishes on the physical rows $C_1$-$C_5$ and on
$C_{10}$.
\end{theorem}

\begin{proof}
By~\eqref{eq:controlled-gen}, the lifted dynamics satisfy
$\dot{\bPsi}=L_{\boldsymbol{f}}\bPsi
+T L_{\boldsymbol{b}_T}\bPsi
+\sum_i\tau_iL_{\boldsymbol{b}_{\tau_i}}\bPsi$.
The thrust and torque terms are exactly represented by
$T\MT\bPsi$ and $\tau_i\Mt{i}\bPsi$, respectively, by
Theorems~\ref{thm:thrust} and~\ref{thm:torque}.
For the drift, Table~\ref{tab:generators} applies the product rule to each
observable and separates its derivative into the retained dictionary
terms and the remainder. For example,
$L_{\boldsymbol{f}}(R_{ij}v_k)
=(\bR\hatw)_{ij}v_k-g\delta_{k3}R_{ij}$.
The retained terms are constant linear combinations of dictionary
elements, defining $\Lf$ row by row; the residual terms define
$\ef$. Thus $L_{\boldsymbol{f}}\bPsi=\Lf\bPsi+\ef$, which establishes
the stated identity. The rows with zero remainder in
Table~\ref{tab:generators} give $\ef=0$ on $C_1$-$C_5$ and $C_{10}$.
\end{proof}

Equation~\eqref{eq:bilmodel} is an exact identity for the lifted dynamics, with the drift remainder $\ef$ accounting explicitly for terms not captured by the dictionary. The control predictor is obtained by neglecting this remainder. Its decomposition over the nonphysical rows is not unique, since
remainder terms, particularly those associated with $C_q$, may also be represented in part by other dictionary elements. Such
choices leave the physical rows and input matrices unchanged. We adopt the decomposition in Table~\ref{tab:generators}, under
which Proposition~\ref{prop:defbound} holds. Since $T$ and $\tau_i$ enter through constant matrices, the identity remains valid for arbitrary input signals, including saturated
feedback.

\begin{remark}\label{rem:drag}
A linear drag force $-m\boldsymbol{K}\bv$, with constant
$\boldsymbol{K}$, contributes $-\boldsymbol{K}\bv$ to
$\dot{\bv}$. Applying the product rule, its contributions to
the $C_5$, $C_7$, $C_9$, and $C_{10}$ rows are, respectively,
$-\boldsymbol{K}\bv,\quad
-R_{ij}(\boldsymbol{K}\bv)_k,\quad
-\omega_a(\boldsymbol{K}\bv)_b,\quad
-v_a(\boldsymbol{K}\bv)_b-v_b(\boldsymbol{K}\bv)_a.$
Each contribution lies in the span of the corresponding observables. Hence, linear drag modifies only the drift generator $\Lf$, leaving the input generators and drift
remainder unchanged. In the $40$-dimensional core of Section~\ref{sec:core}, where $\bv$ appears only in $C_5$, this modification reduces to adding the constant block
$-\boldsymbol{K}$. We include this term in the hardware experiments (Section~\ref{sec:hwctrl}).
\end{remark}

\subsection{The Cost of a Constant Thrust Matrix}
\label{sec:tilterr}

A lift in which thrust acts through a constant matrix must approximate the attitude-dependent thrust direction $\bR\be_3$ by a fixed vector, typically its hover value $\be_3$. The resulting error is quantified by the following proposition.

\begin{proposition}
\label{prop:tilt}
Let $\theta$ denote the tilt angle, defined by
$\cos\theta=\be_3^\top\bR\be_3$. Replacing the thrust direction
$\frac{1}{m}\bR\be_3$ by its hover value $\frac{1}{m}\be_3$
produces the relative direction error
$\|\bR\be_3-\be_3\|=2\sin(\theta/2)$.
\end{proposition}

\begin{proof}
Using $\bR\in\SO$, we obtain
\[
\begin{aligned}
\|\bR\be_3-\be_3\|^2
&=\|\bR\be_3\|^2
-2\be_3^\top\bR\be_3+\|\be_3\|^2\\
&=2-2\cos\theta
=4\sin^2(\theta/2).
\end{aligned}
\]
Taking the square root gives the result.
\end{proof}

For small tilt, the error is $\theta+O(\theta^3)$, whereas the error in the vertical thrust component alone, $1-\cos\theta$, is
second-order. The direction error reaches $52\%$ at $30^\circ$ and
$100\%$ at $60^\circ$. By contrast, the thrust channel in
\eqref{eq:bilmodel} is represented exactly at every attitude. 

\section{A Certified Remainder and a Tracking Bound}
\label{sec:guarantee}

The remainder in Table~\ref{tab:generators} vanishes under pure translation and depends on the angular velocity $\bw$. We
therefore derive an explicit bound in terms of $\|\bw\|$ and
$\|\bv\|$, which is subsequently used to establish a tracking
guarantee. To quantify the gyroscopic contribution to the angular acceleration, define
$c_J:=\max_{\|\boldsymbol{a}\|=1}
\|\bJ^{-1}(\boldsymbol{a}\times\bJ\boldsymbol{a})\|$. It follows that
$\|\dot{\bw}_{\!f}\|\le c_J\|\bw\|^2$. Moreover, in terms of
the extreme eigenvalues $\lambda_{\min}$ and $\lambda_{\max}$
of $\bJ$, this constant satisfies
$c_J\le(\lambda_{\max}-\lambda_{\min})/(2\lambda_{\min})$.
To see this, let
$\mu=(\lambda_{\max}+\lambda_{\min})/2$. Then
$\boldsymbol{a}\times\bJ\boldsymbol{a}
=\boldsymbol{a}\times(\bJ-\mu\boldsymbol{I})\boldsymbol{a}$,
and
$\|\bJ-\mu\boldsymbol{I}\|
=(\lambda_{\max}-\lambda_{\min})/2$.
In particular, $c_J=0$ when the inertia is isotropic.

\begin{proposition}
\label{prop:defbound}
The remainder $\ef$ vanishes on the physical rows $C_1$-$C_5$ and
on $C_{10}$. It also vanishes whenever $\bw=0$ and satisfies
\begin{equation}
\label{eq:defbound}
\begin{aligned}
\|\ef(\bx)\|\le{}&
c_q\|\bw\|+c_6\|\bw\|^2
+\sqrt2\,\|\bw\|\|\bv\|\\
&+c_J\|\bw\|^2\|\bv\|
+2c_J\|\bw\|^3\\
=:{}&\bar e(\|\bw\|,\|\bv\|),
\end{aligned}
\end{equation}
where $c_6=\sqrt2+\sqrt3\,c_J$ and $c_q\le\sqrt{10}$.
Here, $c_q$ is the maximum gain of the $C_q$ remainder block.
\end{proposition}

\begin{proof}
The bound follows by estimating the remainder blockwise using
$\|\bR\hatw\|_F=\sqrt2\|\bw\|$, $\|\bR\|_F=\sqrt3$, and
$\|\boldsymbol{a}\boldsymbol{b}^{\top}\|_F
=\|\boldsymbol{a}\|\|\boldsymbol{b}\|$. For $C_6$, the remainder consists of terms
$(\bR\hatw)\bw^\top$ and $\bR\dot{\bw}_{\!f}^{\top}$, giving
$\|e_{C_6}\|\le(\sqrt2+\sqrt3\,c_J)\|\bw\|^2
=c_6\|\bw\|^2$. The $C_7$ block is bounded by
$\sqrt2\|\bw\|\|\bv\|$. For $C_8$, the remainder is the
symmetric product of $\dot{\bw}_{\!f}$ and $\bw$, whose norm is at most $2\|\dot{\bw}_{\!f}\|\|\bw\|
\le2c_J\|\bw\|^3$. The $C_9$ block satisfies
$\|e_{C_9}\|\le c_J\|\bw\|^2\|\bv\|$.
Finally, the $C_q$ block is linear in $\bw$ and can be written as
$\boldsymbol{M}_q(\bR)\bw$, with
$\boldsymbol{M}_q(\bR)\in\mathbb{R}^{15\times3}$. Thus
$\|e_{C_q}\|\le c_q\|\bw\|$, where
$c_q:=\sup_{\bR\in\SO}\|\boldsymbol{M}_q(\bR)\|_2
\le\sqrt{10}$ by Appendix~\ref{app:cq}.
Summing the block bounds yields~\eqref{eq:defbound}.
The remaining blocks vanish by Table~\ref{tab:generators}, and every
remainder term contains a factor of $\bw$.
\end{proof}

The bound is valid at every attitude and requires no small-rate assumption. Its linear, quadratic, and cubic terms arise, respectively, from $C_q$, $C_6$, and the gyroscopic contribution to $C_8$. For the dictionary in Definition~\ref{def:bilbasis},
numerical maximization over $\SO$ gives the sharper value
$c_q=5/(2\sqrt2)\approx1.77$ (Appendix~\ref{app:cq}).

Since the physical rows have zero remainder and position is itself included in $\bPsi$, the lifted-state error directly bounds the position error, without requiring a decoder. We now establish this
connection for any controller that is input-to-state stable (ISS) with respect to the lifted model. Define
$\boldsymbol{A}(\bu):=\Lf+T\MT+\sum_i\tau_i\Mt{i}$ and
$\bPsi_{\mathrm{ref}}(t):=\bPsi(\bx_{\mathrm{ref}}(t))$.

\begin{theorem}
\label{thm:iss}
Let $\pi:\mathbb{R}^{109}\to(\bR,\bp,\bw,\bv)$ extract the physical
coordinates, and consider the feedback
$\bu=\kappa(\pi\boldsymbol{\zeta},t)$ and the perturbed lifted system
\begin{equation}
\label{eq:pert}
\dot{\boldsymbol{\zeta}}
=\boldsymbol{A}\big(\kappa(\pi\boldsymbol{\zeta},t)\big)
\boldsymbol{\zeta}+\boldsymbol{d}(t),
\qquad
\boldsymbol{\xi}:=\boldsymbol{\zeta}-\bPsi_{\mathrm{ref}}(t).
\end{equation}
Suppose the closed-loop system is ISS with respect to
$\boldsymbol{d}$: there exist a function $U(\boldsymbol{\xi},t)$
and constants $\underline a,\alpha,\lambda>0$ such that, along every solution with bounded $\boldsymbol{d}$,
$U\ge\underline a\|\boldsymbol{\xi}\|$ and
$\dot U\le-\alpha U+\lambda\|\boldsymbol{d}\|$.
Assume also that the physical quadrotor trajectory under
$\bu=\kappa(\bx,t)$ satisfies $\|\bw(t)\|\le W$ and
$\|\bv(t)\|\le\bar v$ for all $t\ge0$. Then
\begin{equation}
\label{eq:issbound}
\limsup_{t\to\infty}
\|\bp(t)-\bp_{\mathrm{ref}}(t)\|
\le
\frac{\lambda}{\underline a\,\alpha}
\bar e(W,\bar v).
\end{equation}
\end{theorem}

\begin{proof}
Let $\boldsymbol{\zeta}(t)=\bPsi(\bx(t))$ be the true lifted trajectory. Since $\pi\boldsymbol{\zeta}=\bx$, it evolves under the same feedback as the physical system. Theorem~\ref{thm:bilmodel}
therefore gives~\eqref{eq:pert} with
$\boldsymbol{d}(t)=\ef(\bx(t))$.

By Proposition~\ref{prop:defbound} and the assumed bounds on $\bw$ and $\bv$, $\|\boldsymbol{d}(t)\|\le\bar e(W,\bar v)$.
The ISS inequality and the comparison lemma then imply
$U(t)\le e^{-\alpha t}U(0)
+\frac{\lambda}{\alpha}\bar e(W,\bar v)$.

Finally, since position is a component of the lifted error,
$\|\bp-\bp_{\mathrm{ref}}\|\le\|\boldsymbol{\xi}\|
\le U/\underline a$. Taking the limit superior yields
\eqref{eq:issbound}.
\end{proof}


\begin{remark}\label{rem:horizon}
The predictor neglects $\ef$, whose effect on the physical dynamics is mediated through $C_6$ (attitude) and $C_8$ (body rate). Under zero torque, neither row has retained drift or thrust contributions (Table~\ref{tab:generators}), giving
$\hat{\bR}(t)=\bR_0(\boldsymbol{I}+t[\bw_0]_\times),
\qquad
\hat{\bw}(t)=\bw_0+t\,\dot{\bw}_{\!f}(\bw_0).$
For constant body rate, the exact attitude is
$\bR(t)=\bR_0\exp(t[\bw_0]_\times)$, so the leading-order attitude error is
$\frac{1}{2}t^2\|[\bw_0]_\times^2\|_F
=(\|\bw_0\|t)^2/\sqrt{2}$.
Thus, prediction accuracy depends on the rotation accumulated over the prediction horizon, whereas the thrust and torque couplings remain exact. Receding-horizon control limits error accumulation by reinitializing the lift from the measured state
at each step. For planned maneuvers, the trajectory-relative model in Section~\ref{sec:refplan} removes this dependence on
$\|\bw\|$.
\end{remark}

\begin{figure*}[!t]\centering
\includegraphics[width=\textwidth]{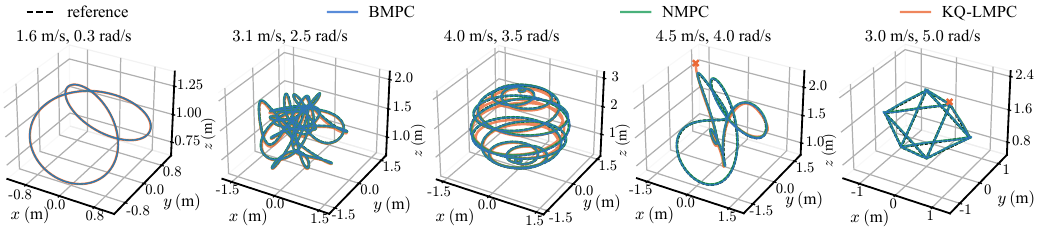}
\caption{Closed-loop tracking in simulation on references of Table~\ref{tab:closedloop}. Panels are ordered by increasing peak body rate: Butterfly, Random Spline, Satellite orbit, Aggressive 3D, Octahedron (left to right).}
\label{fig:longresults}
\vspace{4pt}
\includegraphics[width=\textwidth]{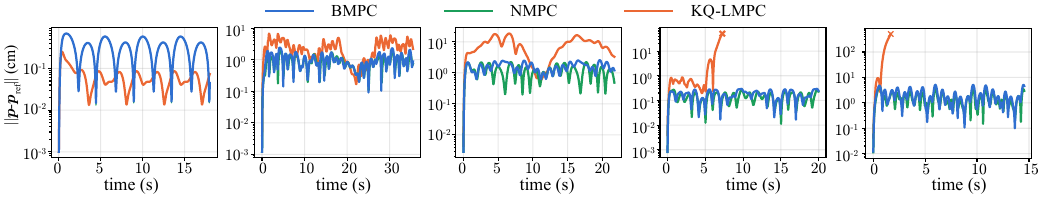}
\caption{Position error versus time (log scale) for the runs of Fig.~\ref{fig:longresults}: Butterfly, Random Spline, Satellite orbit, Aggressive 3D, Octahedron (left to right). NMPC and BMPC overlap throughout. KQ-LMPC diverges on Aggressive~3D~(I) after $7.2$\,s and on the octahedron after $1.7$\,s.}
\label{fig:normerror}\end{figure*}

\section{Trajectory-Relative Koopman Modeling}\label{sec:refplan}
The remainder increases with the body rate, making aggressive maneuvers, such as a flip at $18\,\mathrm{rad/s}$, lie outside the regime in which the state-based model is accurate. Such maneuvers
are typically planned, however, with a prescribed attitude $\bR_r(t)$ and body rate $\bw_r(t)$ satisfying
$\dot{\bR}_r=\bR_r[\bw_r]_\times$. The controller then regulates deviations from this reference rather than the full state. Accordingly, we lift the tracking errors instead of the state itself. This shifts the remainder's dependence from the potentially large reference rate to the tracking-rate error, while the planned motion enters through
known, time-varying coefficients.

Define the error coordinates $\bR_e:=\bR_r^\top\bR$ and $\bw_e:=\bw-\bw_r$, and the known reference-dependent term
$\boldsymbol{c}(t):=-\bJ^{-1}(\bw_r\times\bJ\bw_r)-\dot{\bw}_r$.

\begin{lemma}\label{lem:errdyn}
Along every solution of~\eqref{eq:kin}-\eqref{eq:dyn}, the error coordinates satisfy
\begin{subequations}\label{eq:errdyn}
\begin{align}
\dot{\bR}_e
&=\bR_e[\bw_e]_\times
  +\bR_e[\bw_r]_\times-[\bw_r]_\times\bR_e,\label{eq:errdyn-R}\\
\dot{\bw}_e
&=\dot{\bw}_{\!f}(\bw_e)
  -\bJ^{-1}\big(\bw_e\times\bJ\bw_r
                 +\bw_r\times\bJ\bw_e\big)
  +\boldsymbol{c}+\bJ^{-1}\boldsymbol{\tau},\label{eq:errdyn-w}\\
\dot{\bv}
&=\tfrac{T}{m}\bR_r\bR_e\be_3-g\be_3.\label{eq:errdyn-v}
\end{align}
\end{subequations}
\end{lemma}

\begin{proof}
Differentiating $\bR_e=\bR_r^\top\bR$ and using
$\dot{\bR}_r=\bR_r[\bw_r]_\times$ gives
$\dot{\bR}_e=-[\bw_r]_\times\bR_e+\bR_e[\bw]_\times$.
Substituting $\bw=\bw_e+\bw_r$ yields the attitude equation. For the rate error, substitute $\bw=\bw_e+\bw_r$ into the Euler equation and expand the gyroscopic term:
$\bw\times\bJ\bw=\bw_e\times\bJ\bw_e
+\bw_e\times\bJ\bw_r+\bw_r\times\bJ\bw_e
+\bw_r\times\bJ\bw_r$. Subtracting $\dot{\bw}_r$ gives the stated rate dynamics, with the reference-only terms collected in $\boldsymbol{c}(t)$. Finally, $\bR=\bR_r\bR_e$ gives the velocity
equation.
\end{proof}

The terms in \eqref{eq:errdyn} fall into three distinct groups. The second-order deviation terms
($\bR_e[\bw_e]_\times$ and $\dot{\bw}_{\!f}(\bw_e)$) are responsible for the drift remainder identified earlier. Terms involving the reference trajectory ($\bw_r$, $\boldsymbol{c}$, and $\bR_r$), by contrast, are linear in the deviation coordinates, with known time-varying coefficients. The input
terms retain the same structure as before. Accordingly, let $\boldsymbol{z}$ collect the $52$ observables in classes
$C_1$-$C_6$ and $C_8$, evaluated at
$(\bR_e,\bp,\bw_e,\bv)$: the physical rows, the $27$ products
$R_{e,ij}\omega_{e,k}$, and the $6$ products
$\omega_{e,a}\omega_{e,b}$.

\begin{proposition}
\label{prop:refplan}
There exist constant matrices $\boldsymbol{L}_0$, $\boldsymbol{L}_a$,
$\boldsymbol{G}_a$, $\boldsymbol{E}_{kl}$, and $\boldsymbol{N}_i$,
depending only on $m$, $g$, and $\bJ$, such that the dynamics of
the lifted error state $\boldsymbol{z}$ satisfy
\begin{equation}
\label{eq:refmodel}
\begin{aligned}
\dot{\boldsymbol{z}}
&=\boldsymbol{A}_r(t,\bu)\boldsymbol{z}+\be_r,\\
\boldsymbol{A}_r(t,\bu)
&=\boldsymbol{L}_0
+\sum_a\omega_{r,a}(t)\boldsymbol{L}_a
+\sum_a c_a(t)\boldsymbol{G}_a\\
&\quad+T\sum_{k,l}R_{r,kl}(t)\boldsymbol{E}_{kl}
+\sum_i\tau_i\boldsymbol{N}_i,
\end{aligned}
\end{equation}
where $a,k,l,i\in\{1,2,3\}$, and $\boldsymbol{L}_0$ and
$\boldsymbol{N}_i$ are the restrictions of $\Lf$ and $\Mt{i}$, respectively, to the selected observable classes. The remainder $\be_r$ is confined to $C_6$ and $C_8$ and is obtained from the corresponding entries of Table~\ref{tab:generators} by replacing
$(\bR,\bw)$ with $(\bR_e,\bw_e)$. Consequently:
\begin{enumerate}
    \item[(i)] thrust and torque enter exactly and bilinearly;
    \item[(ii)] the planned motion enters through known,
    time-varying coefficients;
    \item[(iii)] $\be_r$ vanishes on the physical rows and satisfies
    $\|\be_r\|\le c_6\|\bw_e\|^2+2c_J\|\bw_e\|^3$, independently
    of the magnitude of $\bw_r$;
    \item[(iv)] for $\bR_r\equiv\boldsymbol{I}$ and
    $\bw_r\equiv0$, the model reduces to the restriction of
    \eqref{eq:bilmodel} to the selected $52$ observables.
\end{enumerate}
\end{proposition}

\begin{proof}
Differentiating the observables in $\boldsymbol{z}$ using Lemma~\ref{lem:errdyn} and the product rule separates their derivatives into terms involving the reference, the inputs, and the deviation dynamics. The reference-dependent terms are linear in $\boldsymbol{z}$, with coefficients $\omega_{r,a}$, $c_a$, or $TR_{r,kl}$; the input-dependent terms are linear in $\boldsymbol{z}$ with coefficients $T$ or $\tau_i$. These terms define the constant matrices in~\eqref{eq:refmodel}.

For the physical rows, $\dot{\bR}_e$ contains the dictionary terms $\bR_e[\bw_e]_\times$ and the reference-dependent terms $\bR_e[\bw_r]_\times-[\bw_r]_\times\bR_e$. The rate dynamics contain
the quadratic term $\dot{\bw}_{\!f}(\bw_e)$, reference-rate cross terms, the known term $\boldsymbol{c}$, and the torque input.
The velocity dynamics are linear in $\bR_e$ and include the known gravity term. Hence, no remainder arises on the physical rows.

Applying the product rule to $C_6$ and $C_8$ yields the corresponding drift remainders from Table~\ref{tab:generators}, evaluated at
$(\bR_e,\bw_e)$. All other terms in these derivatives are dictionary elements multiplied by known reference quantities or inputs, and are therefore absorbed into $\boldsymbol{A}_r(t,\bu)\boldsymbol{z}$. Thus the remainder is confined to these two classes. The bounds
from Proposition~\ref{prop:defbound} give
$\|\be_r\|\le c_6\|\bw_e\|^2+2c_J\|\bw_e\|^3$, with no dependence on $\bw_r$, establishing (i)-(iii).
When $\bR_r=\boldsymbol{I}$ and $\bw_r=0$, the reference-dependent terms vanish, $\boldsymbol{c}=0$, and the remaining dynamics are precisely the restriction of the original lifted model to the
selected observables. This proves (iv).
\end{proof}

Unlike the state-based model, the reference-dependent terms $[\bw_r]_\times\bR_e$ and the gyroscopic cross terms involving $\bw_r$ couple the observable indices. Consequently, the sparsity that permits the $40$-dimensional core in Proposition~\ref{prop:core}
is lost, and the full classes $C_6$ and $C_8$ are required. The classes $C_7$, $C_9$, $C_{10}$, and $C_q$ are unnecessary because the velocity dynamics depend only on $\bR_e$, without generating
velocity-product observables.

\section{Real-Time Bilinear Model Predictive Control}\label{sec:control}

\subsection{Formulation}\label{sec:linmpc}

Define
$\boldsymbol{A}(\bu):=\Lf+T\MT+\sum_i\tau_i\Mt{i}$.
The lifted predictor evolves according to
$\dot{\hat{\bPsi}}=\boldsymbol{A}(\bu)\hat{\bPsi}$,
with initial condition $\hat{\bPsi}_0=\bPsi(\bx)$ obtained from the measured state, and is discretized using RK4 with step size $\Delta t$. The reference state is lifted directly as $\bPsi_{\mathrm{ref}}=\bPsi(\bx_{\mathrm{ref}})$, eliminating the need for a decoder since the physical state is included in the dictionary.

Over a horizon of $H$ steps, the MPC solves
\begin{equation}\label{eq:linmpc}
\begin{aligned}
\min_{\bu_0,\ldots,\bu_{H-1}}\quad&
\sum_{n=0}^{H-1}
\left(
\|\hat{\bPsi}_n-\bPsi_{\mathrm{ref},n}\|_{\boldsymbol{Q}}^2
+\|\bu_n\|_{\boldsymbol{S}}^2
\right)\\
&+\|\hat{\bPsi}_H-\bPsi_{\mathrm{ref},H}\|_{\boldsymbol{Q}_H}^2,
\end{aligned}
\end{equation}
subject to the input bounds. The matrices $\boldsymbol{Q}$ and $\boldsymbol{Q}_H$ weight only the physical-state rows. The problem is solved using Gauss--Newton sequential quadratic programming,
with each iteration yielding a convex QP.

\subsection{A Lossless Predictive Core}\label{sec:core}

\begin{proposition}\label{prop:core}
For diagonal $\bJ$, let $\mathcal{C}$ comprise the $19$ physical rows, the $18$ products $R_{is}\omega_l$ with $s\ne l$, and the
$3$ products $\omega_a\omega_b$ with $a<b$. For every input $\bu$, the rows of $\boldsymbol{A}(\bu)$ indexed by $\mathcal{C}$ have nonzero entries only in columns indexed by $\mathcal{C}$. Hence,
the $40$-dimensional predictor restricted to $\mathcal{C}$ reproduces the physical-state prediction of the full $109$-dimensional model
exactly.
\end{proposition}

\begin{proof}
The closure of $\mathcal{C}$ follows directly from the generator and drift expressions in Table~\ref{tab:generators}. For attitude entries, the drift $L_{\boldsymbol{f}}R_{ij}=(\bR\hatw)_{ij}$ involves only products $R_{is}\omega_l$ with $s\ne l$, which belong to $\mathcal{C}$. The translational rows satisfy $L_{\boldsymbol{f}}p_k=v_k$ and
$L_{\boldsymbol{f}}v_k=-g\delta_{k3}$, while thrust maps $v_k$ to $R_{k3}/m$.

For diagonal inertia, the drift of each angular-rate component is a constant multiple of the product of the other two rates; for example, $(\dot{\bw}_{\!f})_1
=\frac{J_2-J_3}{J_1}\omega_2\omega_3$, with cyclic expressions for the remaining components. These products are included in $\mathcal{C}$. Torque maps angular rates to constants.

The drift of $R_{is}\omega_l$ contributes the remainder, while its retained torque terms are multiples of $R_{is}$. Similarly, the retained torque derivatives of $\omega_a\omega_b$ are linear
combinations of $\omega_a$ and $\omega_b$, and their drift contributions are assigned to the remainder. Thus, every retained generator action on a core observable lies in $\mathcal{C}$. The resulting closed subsystem therefore reproduces the corresponding entries of the full predictor.
\end{proof}

For non-diagonal $\bJ$, the three products $\omega_a^2$ must also
be included. This reduction lowers the computational cost without
changing the predicted physical state. 

\subsection{Analytic Jacobian}\label{sec:fastjac}

Since $\partial\boldsymbol{A}/\partial u_j=\boldsymbol{M}_j$ is
constant, with $\boldsymbol{M}_1=\MT$ and
$\boldsymbol{M}_{1+i}=\Mt{i}$, the input sensitivity of an RK4 step follows by differentiating its stages. The recursion involves only sparse matrix-vector products. Propagating these sensitivities through the horizon yields the exact Gauss--Newton Jacobian of the discretized predictor, without finite differences or matrix exponentials.

For the reference-based model, the same recursion applies with $\boldsymbol{A}_r$ evaluated at the corresponding RK4 stage times. Moreover, $\partial\boldsymbol{A}_r/\partial T
=\sum_{k,l}R_{r,kl}\boldsymbol{E}_{kl}$ remains independent of the predicted state. Unlike a nonlinear predictor, which requires variational equations along a moving linearization trajectory, the
bilinear model admits this direct sensitivity recursion.

\section{Simulation Results}\label{sec:numval}

We evaluate the proposed construction in simulation with respect to the exactness of the generator representation and the remainder bound, and tracking performance during aggressive maneuvers.

All experiments use the nominal rigid-body plant
\eqref{eq:kin}-\eqref{eq:dyn}, with $m=1.3\,\mathrm{kg}$ and
$\bJ=\mathrm{diag}(0.02,0.03,0.04)\,\mathrm{kg\,m^2}$, giving
$c_J=\tfrac13$. To isolate the effect of the prediction model, all MPC controllers use the same Gauss--Newton solver, horizon
$H=12$, sampling interval $\Delta t=0.02\,\mathrm{s}$, and input constraints. The prediction model is therefore the only difference between controllers.

\subsection{Exactness of the Construction and the Remainder Bound}
\label{sec:val-defect}

We first validate the exact generator representation and the analytical remainder bound. Across 500 randomly sampled states, the thrust and torque matrices reproduce their respective analytical generators with relative residuals of \(4.9\times10^{-13}\) and below \(3\times10^{-11}\), respectively, consistent with the numerical precision of the finite-difference reference. Moreover, the computed sparsity patterns match exactly the nonzero counts established in Theorems~\ref{thm:torque} and~\ref{thm:thrust}, confirming the predicted structure of both generators. To verify the polynomial closure property, we evaluate the matrix of products \(S\) over 4000 randomly sampled rotations. Its numerical rank is 22, increasing to 25 upon augmentation with \(\{1,R_{mn}\}\), in agreement with Theorem~\ref{thm:pw}. We further evaluate the expansions in Appendix~\ref{app:MT} on orthogonal reflections (\(\det\bR=-1\)). Their failure to close confirms that the thrust construction relies on the cofactor identity specific to \(\SO\), rather than orthogonality alone.

\begin{figure}[!t]\centering
\includegraphics[width=\columnwidth]{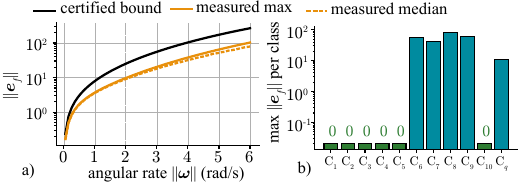}
\caption{Drift-remainder validation. (a) Maximum and median $\|\ef\|$ over sampled attitudes and directions, compared with the bound of Proposition~\ref{prop:defbound}. (b) Per-class maximum; the physical rows and $C_{10}$ have zero remainder.}
\label{fig:defect}\end{figure}

We next assess the validity and tightness of the analytical remainder bound~\eqref{eq:defbound} over \(\SO\times\{\|\bw\|\leq6,\ \|\bv\|\leq5\}\). The bound holds at every sampled point, with the maximum ratio \(\|\ef\|/\text{bound}\) reaching 0.92, indicating a reasonably tight upper bound over the tested domain. In particular, the bounds associated with the \(C_7\), \(C_9\), and \(C_q\) blocks are attained to within \(10^{-3}\). In contrast, the remainder contributions associated with \(C_1\)–\(C_5\) and \(C_{10}\) vanish to machine precision, consistent with the exact cancellations predicted by the analysis (Fig.~\ref{fig:defect}).

\subsection{Closed-Loop Tracking Performance}\label{sec:closedloop}

\begin{table}[!t]
\centering
\caption{Simulation: Closed-loop tracking performance across reference trajectories. RMS position error (cm).}
\label{tab:closedloop}
\setlength{\tabcolsep}{3pt}
\begin{tabular}{@{}lccc|ccc@{}}
\toprule
Trajectory & \shortstack{$v_{\max}$\\(m/s)} & \shortstack{tilt\\($^\circ$)} & \shortstack{$\|\bw\|_{\max}$\\(rad/s)} & NMPC & \shortstack{BMPC\\(ours)} & \shortstack{KQ-\\LMPC}\\
\midrule
Butterfly          & $1.6$ & $11$ & $0.3$ & $0.36$ & $0.36$ & $0.06$\\
Random spline      & $3.1$ & $42$ & $2.5$ & $0.99$ & $1.11$ & $2.88$\\
Satellite orbit    & $4.0$ & $50$ & $3.5$ & $1.29$ & $1.66$ & $9.36$\\
Aggressive 3D (I)  & $4.5$ & $59$ & $4.0$ & $1.52$ & $1.87$ & div.\\
Aggressive 3D (II) & $4.5$ & $53$ & $4.0$ & $1.78$ & $2.32$ & div.\\
Octahedron & $3.0$ & $47$ & $5.0$ & $1.63$ & $2.24$ & div.\\
\bottomrule
\end{tabular}\\[2pt]
\end{table}

\textit{Controllers.} We compare three model predictive controllers. \emph{BMPC} uses the proposed 40-dimensional bilinear model~\eqref{eq:bilmodel} for prediction. \emph{NMPC} uses the true plant dynamics and serves as an ideal-model benchmark. \emph{KQ-LMPC}~\cite{rajkumar2025real} uses the model with 45 observables and the corresponding MPC predictor
$\dot{\boldsymbol{X}}=\boldsymbol{A}\boldsymbol{X}+\mathcal{B}(\bx^\ast)\tilde{\bu},
\,
\tilde{\bu}=[T;\,\boldsymbol{\tau}-\bw^\ast\times\bJ\bw^\ast],$ where the input matrix and gyroscopic compensation are evaluated along the previously predicted trajectory \(\bx^\ast\). All three controllers use the analytical Jacobian of their respective prediction models.

\textit{Reference Trajectories and Closed-Loop Performance.}
We evaluate tracking effectiveness on six references ordered by increasing peak body rate: a butterfly, a random spline, a satellite orbit, two sum-of-sinusoids trajectories, and an octahedron (Table~\ref{tab:closedloop}). Only the butterfly remains within the \(1/\sqrt{2}\,\mathrm{rad/s}\) operating envelope of KQ-LMPC; the others reach peak speeds of \(3.1\)--\(4.5\,\mathrm{m/s}\) and
peak body rates of \(2.5\)--\(5\,\mathrm{rad/s}\). BMPC and NMPC track all six references, with the RMS error of BMPC within \(0.61\,\mathrm{cm}\) of that of
NMPC (Figs.~\ref{fig:longresults}--\ref{fig:normerror}). KQ-LMPC, in contrast, degrades as soon as it leaves its envelope: its error grows to \(2.6\times\) and \(5.6\times\) that of BMPC on the random spline and the satellite orbit, and it diverges on the three trajectories with peak body rates of
\(4\)--\(5\,\mathrm{rad/s}\).

\begin{figure}[!t]\centering
\includegraphics[width=\columnwidth]{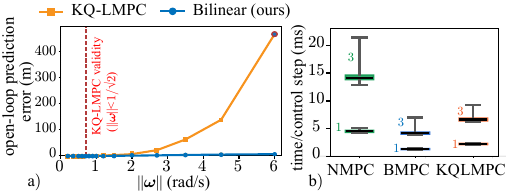}
\caption{(a) Open-loop position prediction error under free rotation at hover thrust and zero torque, versus initial body rate. (b) Per-step computation time over all simulated references, for $1$ and $3$ iterations per step.}
\label{fig:olcompare}
\end{figure}

\emph{Open-Loop Model Validation.}
Figure~\ref{fig:olcompare}a isolates the prediction models by comparing their open-loop forecasts. Over the MPC horizon, the bilinear core predicts position $15$-$40\times$ more accurately than KQ-LMPC across all tested body rates. This advantage stems from the exact representation of position as a physical observable in our model, whereas KQ-LMPC reconstructs it through the truncated series $(\boldsymbol{\Omega}^\top)^k\bR^\top\bp$, whose error accumulates with body rate and distance from the origin.
\begin{table}[!t]\centering
\caption{Attitude prediction error (deg) of the plain $40$-dimensional core and of the model along a plan for a roll.}
\label{tab:refplan}
\setlength{\tabcolsep}{5pt}
\begin{tabular}{@{}ccccc@{}}
\toprule
Planned rate & \multicolumn{2}{c}{Plain core} & \multicolumn{2}{c}{Along the plan}\\
(rad/s) & $0.1$\,s & $0.4$\,s & $0.1$\,s & $0.4$\,s\\
\midrule
$3$  & $0.6$  & $19$   & $0.05$ & $1.9$\\
$6$  & $3.6$  & $72$   & $0.05$ & $2.1$\\
$12$ & $19$   & $162$  & $0.06$ & $1.9$\\
$18$ & $42$   & lost   & $0.08$ & $1.4$\\
$24$ & $71$   & lost   & $0.10$ & $0.8$\\
\bottomrule
\end{tabular}\\[2pt]
{\footnotesize ``lost'': the error exceeds $130^\circ$ by $0.2$\,s.}
\end{table}

\textit{Trajectory-relative Modeling Performance.}
Table~\ref{tab:refplan} compares attitude prediction for a roll at a constant planned rate when the vehicle deviates from the plan by $\|\bw_e\|=1.2$\,rad/s. The error of the plain core grows rapidly with the planned rate: at $18$\,rad/s it reaches $42^\circ$ after $0.1$\,s and loses
the attitude within $0.2$\,s. The model along the plan instead stays within $2.1^\circ$ over $0.4$\,s at every planned rate from $3$ to $24$\,rad/s,
because its residual depends on the deviation $\bw_e$ rather than on the planned rate. The accurate envelope therefore moves with the plan; a large
unplanned rotation, however, still produces a large $\bw_e$ and is not covered.

\subsection{Computational Cost}\label{sec:comp}


Figure~\ref{fig:olcompare}b compares the per-step computational costs of the controllers. Since all controllers use the same solver and are implemented in equally optimized code, we report relative runtimes rather than absolute values. Despite
similar lifted dimensions ($45$ for KQ-LMPC and $40$ for BMPC), KQ-LMPC requires $1.6$--$1.7\times$ the computation time of BMPC. This overhead is primarily structural: its state-dependent input matrix $\mathcal{B}(\bx^\ast)$ must be
recomputed at each of the $H$ prediction stages, accounting for approximately half of its runtime. BMPC, in contrast, uses constant input matrices owing to its exact bilinear coupling. This runtime comparison should not be interpreted as evidence that BMPC is faster than NMPC in compiled implementations. Interpreted execution disproportionately penalizes the numerous small operations required to evaluate rigid-body sensitivities. Indeed, on our flight computer, compiled NMPC is faster than BMPC
(Section~\ref{sec:hwtracking}).

\section{Hardware Experiments}\label{sec:hw}

\begin{table*}[!t]\centering
\caption{Hardware Results: Torque-level path tracking: comparison of BMPC and NMPC.}
\label{tab:kakute}
\setlength{\tabcolsep}{4.5pt}
\begin{tabular}{@{}lcccccccccccc@{}}
\toprule
 & & \multicolumn{2}{c}{$v_{\max}$ (m/s)} & & & \multicolumn{2}{c}{3D RMS (cm)} & \multicolumn{2}{c}{height RMS (cm)} & \multicolumn{2}{c}{max (cm)} & \\
\cmidrule(lr){3-4}\cmidrule(lr){7-8}\cmidrule(lr){9-10}\cmidrule(lr){11-12}
Path & $T$ (s) & ref. & flown & tilt ($^\circ$) & $|\bw|$ (rad/s) & BMPC & NMPC & BMPC & NMPC & BMPC & NMPC & $p$\\
\midrule
Octahedron          & $15$ & $1.46$ & $1.41$ & $21.4$ & $1.14$ & $8.3\pm1.6$  & $8.8\pm0.1$  & $3.1$ & $2.4$ & $15.8$ & $18.2$ & $0.62$\\
Cruise              & $38$ & $2.00$ & $2.12$ & $23.3$ & $1.10$ & $12.0\pm0.9$ & $11.7\pm0.6$ & $1.9$ & $1.5$ & $24.9$ & $23.8$ & $0.73$\\
Lissajous $(3,4,7)$ & $45$ & $1.87$ & $2.00$ & $18.1$ & $1.05$ & $7.0\pm0.3$  & $7.0\pm0.2$  & $1.9$ & $1.7$ & $16.4$ & $16.1$ & $0.97$\\
Lorenz              & $39$ & $1.06$ & $1.25$ & $18.3$ & $1.13$ & $8.3\pm0.4$  & $8.1\pm0.4$  & $1.7$ & $1.5$ & $18.8$ & $18.3$ & $0.66$\\
Satellite           & $38$ & $1.44$ & $1.40$ & $16.6$ & $0.87$ & $8.1\pm0.7$  & $7.9\pm0.4$  & $1.2$ & $1.1$ & $18.1$ & $16.6$ & $0.63$\\
\midrule
All $30$ runs       &      &        &        &        &        & $8.73$       & $8.70$       & $2.0$ & $1.7$ & $18.8$ & $18.6$ & $0.93^{\ast}$\\
\bottomrule
\end{tabular}\\[2pt]
{\footnotesize $^{\ast}$Exact stratified permutation test. Solve time on the Raspberry Pi~5, median ($99$th percentile): BMPC $2.79$ ($3.14$)\,ms, NMPC $1.88$ ($2.21$)\,ms; control period $10$\,ms.}
\end{table*}

We evaluate onboard bilinear MPC in two experimental regimes: (i) 3D path tracking, and (ii) a planned $360^\circ$ flip at $18$\,rad/s using the maneuver-lifted model of Section~\ref{sec:refplan}, which extends accurate prediction beyond the range of the unplanned model (Table~\ref{tab:refplan}). Both controllers operate directly at the thrust-torque level, without lower-level attitude or rate control, thereby exercising the complete rotational dynamics and torque generators $\Mt{i}$. As for simulations, both controllers differ only in their prediction models.

\begin{figure}[!t]\centering
\includegraphics[width=0.95\columnwidth]{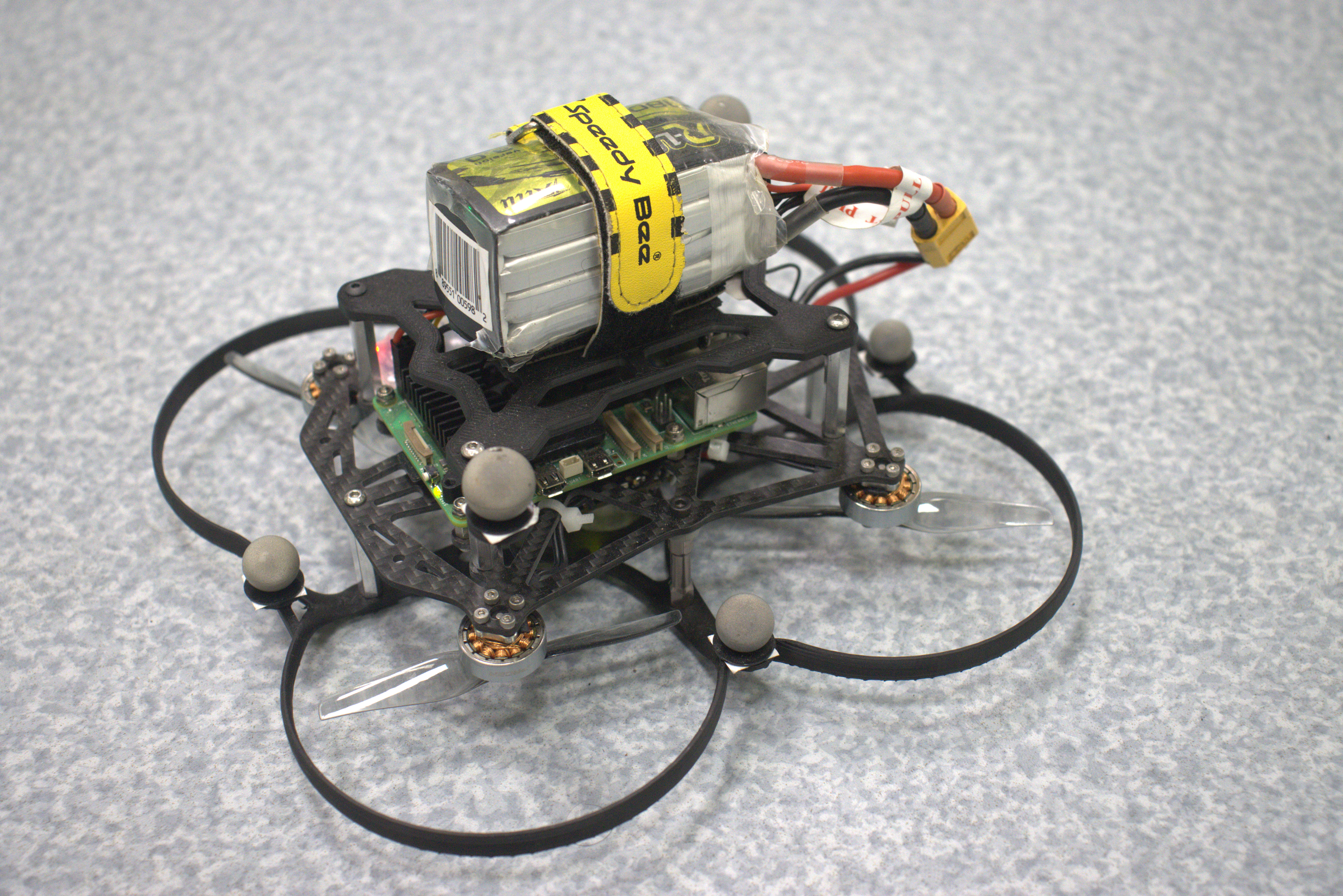}
\caption{Experimental platform: a $0.484$\,kg quadrotor with a
  Raspberry~Pi~5 companion computer and a Kakute H7 Mini flight controller running PX4. Reflective markers provide Qualisys motion-capture measurements, fused with the
  onboard IMU.}
\label{fig:quad}
\end{figure}

\subsection{Experimental Platform}\label{sec:hwplatform}

\begin{figure*}[!t]\centering
\includegraphics[width=\textwidth]{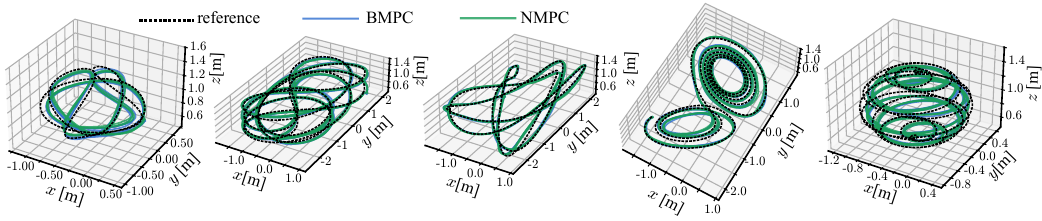}
\caption{Hardware results: Onboard torque-level tracking of five three-dimensional trajectories, each repeated three times for both controllers: octahedron, cruise, Lissajous, Lorenz, and satellite.}
\label{fig:kakute-paths}
\end{figure*}

Experiments are conducted on a $0.484$\,kg quadrotor (Fig.~\ref{fig:quad}) with a $53$\,mm rotor offset, equipped with a Kakute H7 Mini running PX4~v1.17 and a Raspberry Pi~5. The inertia, measured using a bifilar pendulum, is $\bJ=\mathrm{diag}(0.920,1.212,1.113)\times10^{-3}$\,kg\,m$^2$, with an estimated uncertainty of $\pm1.4\%$ ($c_J=0.13$). Model matrices are constructed analytically from the measured mass and inertia, without fitting to flight data.

The onboard controller interfaces directly with PX4's offboard thrust-and-torque command interface, bypassing its position, attitude, and rate controllers. Motor thrust is calibrated as $f_i=k_f(u_i+c)$, where $u_i\in[0,1]$, $c=0.064$ is measured on a thrust stand, and $k_f=2.3$-$2.5$\,N per command unit is estimated from steady-hover commands before each run. Qualisys motion capture provides position and heading measurements, fused with the onboard IMU by PX4. The resulting state estimates agree with motion capture to a mean position error of $1.3$\,cm (95th percentile: $3.1$\,cm) and a mean velocity error of $2.4$\,cm/s. State estimates are supplied to the MPC at $100$\,Hz, while gyroscope measurements are available at $250$\,Hz.

\subsection{Controller Implementation}\label{sec:hwctrl}

\begin{figure*}[!t]\centering
\includegraphics[width=\textwidth]{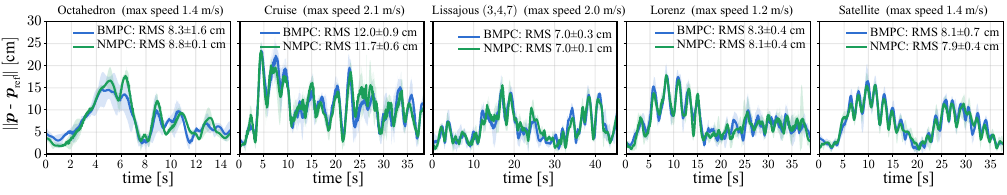}
\caption{Position error $\|\bp-\bp_{\mathrm{ref}}\|$ for the octahedron, cruise, Lissajous, Lorenz, and satellite, in that order. Lines show the mean and shaded bands the range over three runs. Errors in the fastest quarter are $1.2$--$1.8\times$ those in the slowest quarter, reaching $3.7\times$ on the satellite orbit.}
\label{fig:kakute-err}
\end{figure*}

With diagonal inertia, \emph{BMPC} uses the $40$-dimensional
lifted core, while \emph{NMPC} uses the $18$-dimensional rigid-body state. Both controllers employ the same condensed C++ Gauss--Newton real-time iteration solver, with one iteration per control step, a box-constrained QP, and an RK4 integrator. The prediction step is $\Delta t=10$\,ms, with a horizon of $H=40$ ($0.4$\,s), and both controllers run at $100$\,Hz. They share identical cost functions, input constraints, and analytical predictor sensitivities. The objective penalizes position, velocity, body rates, tilt ($R_{13}, R_{23}$), heading ($R_{21}$), and scaled control inputs. The corresponding weights are $\boldsymbol{Q}_p=\mathrm{diag}(200,200,300)$, $\boldsymbol{Q}_v=\mathrm{diag}(20,20,26)$, and $\boldsymbol{Q}_\omega=\mathrm{diag}(0.3,0.3,0.24)$, with unit tilt and input weights and a heading weight of $100$. The input constraints are $T\in[0.4,1.7]\,mg$ and $|\boldsymbol{\tau}|\le(0.06,0.06,0.015)$\,N\,m.

In addition, both controllers use identical compensations external to their prediction models:

\begin{itemize}
    \item \emph{Delay Compensation.} State estimates are propagated to the expected actuation time using gyroscope measurements, issued commands, and a first-order motor model with a $30$\,ms time constant. In-flight doublet tests indicate total roll, pitch, and thrust delays of $38$-$58$\,ms.

    \item \emph{Linear Drag.} Both prediction models incorporate horizontal drag through $-m\boldsymbol{K}\bv$, with $\boldsymbol{K}=\mathrm{diag}(0.3,0.3,0)$\,s$^{-1}$, preserving the bilinear lifting structure (Remark~\ref{rem:drag}). The same drag model is used in the reference thrust computation. This compensation reduces the position error from $13.7$ to $9.3$\,cm and the observed tracking lag from $110$ to $33$-$40$\,ms.
\end{itemize}

\subsection{3D Path Tracking}\label{sec:hwtracking}

\begin{figure*}[!t]\centering
\includegraphics[width=0.9\textwidth]{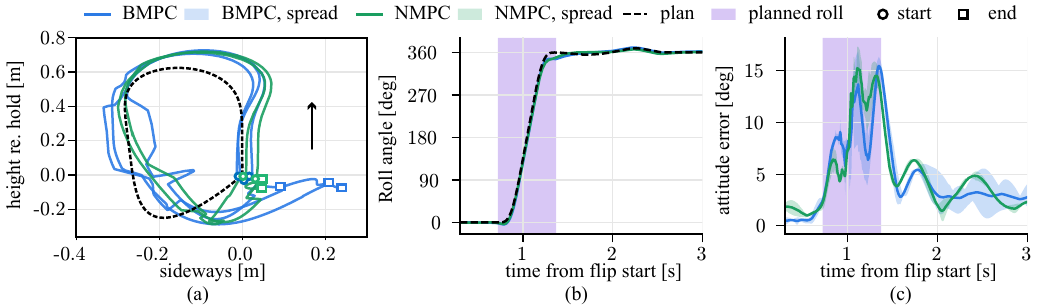}
\caption{Hardware results: $360^\circ$ flips using trajectory-relative Koopman modeling, showing all successful trials (BMPC: 4; NMPC: 4). (a) Flip trajectories relative to the hold point, (b) roll angle over time, and (c) attitude error relative to the planned maneuver over time.}
\label{fig:kakute-flip}\end{figure*}

\emph{Experimental Protocol and Tracking Performance.}
We evaluate five three-dimensional trajectories (Table~\ref{tab:kakute}, Fig.~\ref{fig:kakute-paths}): an octahedron, a random closed \emph{cruise} path, a $(3,4,7)$-frequency Lissajous knot, a Lorenz attractor, and the satellite orbit. Each controller executes every trajectory three times.

BMPC achieves tracking accuracy statistically equivalent to NMPC across the five trajectories (Table~\ref{tab:kakute}, Figs.~\ref{fig:kakute-paths} and~\ref{fig:kakute-err}). Their pooled 3D RMS errors are $8.73$ and $8.70$\,cm, respectively, yielding a path-averaged difference of $0.03$\,cm ($90\%$ CI: $[-0.41,0.46]$\,cm; permutation $p=0.93$). No individual trajectory exhibits a significant difference ($p=0.62$-$0.97$), and the largest mean gap is only $0.5$\,cm. Moreover, the confidence interval lies entirely within the $\pm0.6$\,cm equivalence margin ($6.9\%$ of the mean RMS error), establishing equivalence under a two one-sided tests. On the fastest trajectory (cruise), both controllers achieve approximately $12$\,cm RMS error at speeds up to $2.1$\,m/s and tilt angles of $23^\circ$. Maximum tracking error, altitude error, peak tilt, and body rates are likewise comparable. These results demonstrate that BMPC retains NMPC-level tracking performance under realistic latency, actuation dynamics, and aerodynamic disturbances.


\emph{Real-Time Computational Performance.}
Both controllers execute single-threaded at real-time priority on a single Raspberry Pi~5 core. The measured control-loop period is $10.00$\,ms at the median and at most $10.1$\,ms. BMPC has a median solve time of $2.79$\,ms ($3.14$\,ms at the 99th percentile), compared with $1.88$\,ms ($2.21$\,ms) for NMPC. Thus, the bilinear predictor incurs approximately $0.9$\,ms additional computation per solve, without offering a computational advantage over the rigid-body model. Nevertheless, both controllers comfortably meet the $100$\,Hz control rate. This establishes the feasibility of real-time onboard bilinear MPC at the torque-command level with a $0.4$\,s prediction horizon.

\subsection{Aggressive Maneuver: A Planned 360° Flip}
\label{sec:hwflip}

Path-tracking experiments remain below $1.2$\,rad/s, whereas a $360^\circ$ flip reaches $18$\,rad/s, well beyond the regime in which the unplanned model retains accurate attitude predictions (Table~\ref{tab:refplan}). We therefore evaluate the maneuver-lifted model on this aggressive trajectory, testing whether MPC can maintain control throughout the rotation, including the inverted phase.

\emph{Maneuver Design and Control Strategy.}
The offline plan, defined relative to the hover point, consists of a climb, a $0.65$\,s full rotation about the body $x$-axis at a peak angular rate of $18$\,rad/s ($1030^\circ$/s), and a recovery. The trajectory rises $0.62$\,m above and descends $0.25$\,m below the initial hover point. Planned thrust and torques provide feedforward inputs. BMPC uses the $52$-dimensional time-varying bilinear model~\eqref{eq:refmodel}, while NMPC uses the rigid-body dynamics expressed in the same error coordinates. Both controllers share the same solver, cost function, and input constraints: $T\in[0.3,1.98]\,mg$ and $|\tau_i|\leq0.28$\,N\,m.

\emph{Experimental Results.}
We report eight flips from the final experimental session (four BMPC and four NMPC); the maneuver is illustrated in Fig.~\ref{fig:hero}, with quantitative results in Table~\ref{tab:kakute-flip} and Fig.~\ref{fig:kakute-flip}. All eight flights complete the planned rotation, reaching peak body rates of $17.7$-$18.2$\,rad/s. BMPC closely matches NMPC in attitude tracking during the flip: peak errors are $15.5\pm1.7^\circ$ and $14.9\pm2.2^\circ$, respectively ($p=0.68$), while RMS errors are $9.5^\circ$ and $9.4^\circ$, close to the simulated prediction of $14^\circ$ peak error. Errors are evaluated against the planned trajectory at the corresponding measurement timestamps to account for estimator latency, which would otherwise introduce up to $15^\circ$ of apparent attitude error at the peak angular rate. Both controllers exhibit an approximately $0.1$\,m upward deviation from the planned trajectory, indicating residual thrust overestimation.

These experiments demonstrate real-time onboard torque-level MPC
using the proposed bilinear models, with NMPC-comparable tracking
across five 3D paths and a planned flip. The close agreement between BMPC and NMPC observed in simulation is also preserved in hardware, showcasing the high fidelity of the proposed analytical Koopman model.

\begin{table}[!t]\centering
\caption{Torque-level $360^\circ$ flip using BMPC and NMPC.}
\label{tab:kakute-flip}
\setlength{\tabcolsep}{3.5pt}
\begin{tabular}{@{}lcc@{}}
\toprule
 & BMPC (ours) & NMPC\\
\midrule
Flip trials & $4$ & $4$ \\
Peak roll rate (rad/s; plan $18.0$) & $17.9$-$18.2$ & $17.7$-$17.9$\\
Peak roll attitude error (deg) & $15.5\pm1.7$ & $14.9\pm2.2$\\
RMS roll attitude error (deg) & $9.5\pm1.4$ & $9.4\pm2.2$\\
Max.\ post-roll att.\ error (deg) & $14.6\pm1.7$ & $11.6\pm1.0$\\
Max.\ height above hold (m; plan $0.62$) & $0.71$-$0.73$ & $0.71$-$0.73$\\
Min.\ height (m; plan $-0.25$) & $-0.29$-$-0.22$ & $-0.29$-$-0.27$\\
Max.\ position error (cm) & $23.7\pm5.9$ & $16.4\pm0.2$\\
Median solve time (ms) & $5.1$ & $1.9$\\
\bottomrule
\end{tabular}
\end{table}

\section{Conclusion}\label{sec:concl}
We showed that a finite-dimensional Koopman model of the quadrotor can represent the thrust and torque inputs exactly at every attitude, while the drift necessarily leaves a residual. Building on this distinction, we constructed a bilinear model that confines all approximation to an explicitly bounded drift residual, which vanishes on the physical states and, along planned maneuvers, depends only on the deviation from the plan. In simulation, the resulting bilinear MPC matched the exact-plant NMPC on aggressive trajectories at body rates at which an existing analytical Koopman controller, KQ-LMPC~\cite{rajkumar2025real} diverges. Because the model is built analytically from the vehicle's mass and inertia alone, it transferred directly to hardware without any fitting to flight data, yielding results comparable to the baseline NMPC across aggressive 3D trajectories and consistent with the simulation results. These results show that analytically structured Koopman models can deliver NMPC-level performance in aggressive flight. 

Future work will adapt the model online to aerodynamic effects and parameter changes, with convergence guarantees.

\bibliographystyle{ieeetr}
\bibliography{citation.bib}

\appendix
\subsection{Entries of the torque matrices}\label{app:Mtau}
With $\kappa_l=(\bJ^{-1})_{li}$ and rows and columns indexed by observables, the nonzero entries of $\Mt{i}$ are
\begin{align}
[\Mt{i}]_{\omega_l,\,1}&=(\bJ^{-1})_{li}, \label{eq:tau1}\\
[\Mt{i}]_{R_{ab}\omega_l,\,R_{ab}}&=(\bJ^{-1})_{li}, \label{eq:tau2}\\
[\Mt{i}]_{\omega_a\omega_b,\,\omega_b}&=(\bJ^{-1})_{ai}\ \ (a<b),\label{eq:tau3}\\
[\Mt{i}]_{\omega_a\omega_b,\,\omega_a}&=(\bJ^{-1})_{bi}\ \ (a<b),\\
[\Mt{i}]_{\omega_a^2,\,\omega_a}&=2(\bJ^{-1})_{ai},\label{eq:tau4}\\
[\Mt{i}]_{\omega_av_b,\,v_b}&=(\bJ^{-1})_{ai}.\label{eq:tau5}
\end{align}
Counting index tuples gives $3+27+9+9=48$ nonzeros for generic $\bJ$, and $1+9+3+3=16$ when only $(\bJ^{-1})_{ii}\ne0$.

For diagonal $\bJ$ the drift matrix $\Lf$ of Table~\ref{tab:generators} has $40$ nonzeros: $18$ entries $\pm1$ in the $C_2$ rows, $3$ entries $1$ in the $C_3$ rows, $3$ Euler coefficients in the $C_4$ rows, $15$ entries $-g$ (one in $C_5$, nine in $C_7$, three in $C_9$, two in $C_{10}$) and one entry $-2g$ (row $v_3^2$).

\subsection{Entries of \texorpdfstring{$\boldsymbol{M}_T$}{MT} and the 12 identities}\label{app:MT}
\begin{lemma}\label{lem:so3}
For any $\bR\in\SO$, the following identities hold:
(i)
$\displaystyle
\sum_s R_{sa}R_{sb}
=\delta_{ab}
=\sum_s R_{as}R_{bs}.
$
(ii)
$\bR$ equals its cofactor matrix, i.e.,
$R_{ij}
=R_{i'j'}R_{i''j''}
 -R_{i'j''}R_{i''j'},$
where $(i,i',i'')$ and $(j,j',j'')$ are cyclic
permutations of $(1,2,3)$.
\end{lemma}

\begin{proof}
Identity (i) follows from
$\bR^\top\bR=\bR\bR^\top=\boldsymbol{I}$.
For (ii), recall that
$\bR^{-1}=\operatorname{cof}(\bR)^\top/\det(\bR)$.
Since $\bR^{-1}=\bR^\top$ and $\det(\bR)=1$,
we obtain $\bR=\operatorname{cof}(\bR)$.
\end{proof}

Identity (ii) is specific to proper rotations and does not hold for reflections. In particular, unlike (i), it enables the reduction of products $R_{ij}R_{kl}$ with $i\ne k$ and $j\ne l$. This identity is essential for representing the spin-one component in Theorem~\ref{thm:pw}.

\emph{Rows of $\MT$ outside $C_7$}, in units of $1/m$: $v_l\mapsto R_{l3}$; $\omega_av_b\mapsto R_{b3}\omega_a$; $v_av_b\mapsto R_{a3}v_b+R_{b3}v_a$ for $a<b$; $v_a^2\mapsto2R_{a3}v_a$.

\emph{Rows in $C_7$.}
The row corresponding to $R_{ij}v_k$ is obtained by
expanding $R_{ij}R_{k3}$ in the dictionary
$\{1,R_{mn},q_{abc}\}$. For the $15$ triples
$(i,j,k)$ in Definition~\ref{def:bilbasis}, this product
is itself the dictionary element $q_{ijk}$. The remaining
$12$ products reduce as follows:
{\footnotesize
\begin{equation*}
\begin{aligned}
R_{23}R_{13}&=q_{132}, &
R_{21}R_{13}&=q_{112}+R_{32},\\
R_{33}R_{13}&=q_{133}, &
R_{22}R_{13}&=q_{122}-R_{31},\\
R_{33}R_{23}&=q_{233}, &
R_{31}R_{13}&=q_{113}-R_{22},\\
R_{31}R_{33}&=-q_{111}-q_{212}, &
R_{32}R_{13}&=q_{123}+R_{21},\\
R_{32}R_{33}&=-q_{121}-q_{222}, &
R_{31}R_{23}&=q_{213}+R_{12},\\
R_{33}^2&=1-q_{131}-q_{232}, &
R_{32}R_{23}&=q_{223}-R_{11}.
\end{aligned}
\end{equation*}
}

These reductions follow directly from Lemma~\ref{lem:so3}. In the left column, the first three identities follow from commutativity of scalar products; the next two follow from orthogonality of columns $1$ and $3$, and columns $2$ and
$3$, respectively; and the last follows from the unit norm of column $3$. The identities in the right column follow from the cofactor identity (ii). For example, $R_{32}=R_{13}R_{21}-R_{11}R_{23}$
gives $R_{21}R_{13}=q_{112}+R_{32}$.
All twelve identities were also verified numerically to machine precision. This establishes
Lemma~\ref{lem:valid}.

\emph{Nonzero counts.}
The rows in $C_7$ contain $15+22=37$ nonzero entries,
of which $9$ are negative. Consequently, $\MT$ has
$3+37+9+9=58$ nonzero entries: $46$ equal to $1/m$,
$9$ equal to $-1/m$, and $3$ equal to $2/m$.

\subsection{The constant $c_q$}\label{app:cq}

\begin{lemma}\label{lem:cq}
For any $\bR\in\SO$ and $\bw$, the norm of the $C_q$
block of $\ef$ satisfies
$\|(\ef)_{C_q}\|\leq\sqrt{10}\,\|\bw\|$.
Consequently, $c_q\leq\sqrt{10}$, independent of the
choice of $15$ products in $C_q$.
\end{lemma}

\begin{proof}
The $C_q$ block contains $15$ of the $27$ products
$x_{abc}+y_{abc}$, where
$x_{abc}:=(\bR\hatw)_{ab}R_{c3}$ and
$y_{abc}:=R_{ab}(\bR\hatw)_{c3}$. Its squared norm
is therefore bounded by
\[
\|(\ef)_{C_q}\|^2
\leq\sum_{a,b,c}(x_{abc}+y_{abc})^2
\leq 2\sum_{a,b,c}x_{abc}^2
  +2\sum_{a,b,c}y_{abc}^2.
\]
Using the orthogonality of $\bR$, the two sums evaluate to
$\sum_{a,b,c}x_{abc}^2
=\|\bR\hatw\|_F^2\|\bR\be_3\|^2
=2\|\bw\|^2$ and
$\sum_{a,b,c}y_{abc}^2
=\|\bR\|_F^2\|\bR\hatw\be_3\|^2
=3\|\bw\times\be_3\|^2
\leq3\|\bw\|^2$.
Combining these inequalities gives
$\|(\ef)_{C_q}\|^2\leq 2(2+3)\|\bw\|^2
=10\|\bw\|^2$, proving the claim.
\end{proof}

The bound $\sqrt{10}$ is used in
Proposition~\ref{prop:defbound}. For the specific
dictionary in Definition~\ref{def:bilbasis}, however,
it is conservative. Numerical maximization of
$\lambda_{\max}(\boldsymbol{M}_q^\top\boldsymbol{M}_q)$
over $\SO$, using random initializations, yields
$25/8$ to twelve-digit precision, corresponding to
$c_q=5/(2\sqrt{2})\approx1.768$. We use this sharper
value in Fig.~\ref{fig:defect}, reporting it as a
numerical result rather than a theoretical bound.
\end{document}